%% file: main.tex
\documentclass[11pt,table]{ai2}
\usepackage[utf8]{inputenc}

\usepackage{amsmath}
\usepackage{amssymb}

\newcommand{\dc}{computer use}
\newcommand{\dr}{robotic manipulation}

\newcommand{\ourmethod}{LabWM}
\newcommand{\physicalide}{LabWM-IDE}
\newcommand{\ontology}{Lab Ontology}

\newcommand{\benchmarkbold}[1]{\textbf{#1}}
\newcommand{\modellogo}[1]{\raisebox{-0.22em}{\includegraphics[height=1.25em]{assets/model-logos/#1.png}}\hspace{0.35em}}

\title{\parbox{\linewidth}{%
  \setstretch{1}\centering\color{ai2foreground}%
  \normalfont\fontsize{19pt}{22pt}\selectfont
  The Laboratory as a World Model:\\
  An Agentic Physical AI Platform for Science\par
}}

\DeclareRobustCommand{\teamicon}{%
  \raisebox{-0.71em}[1.26em][0.54em]{%
    \includegraphics[height=2.15em]{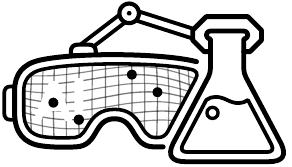}}\hspace{0.38em}}
\authorOne{\teamicon LabOS Team}
\hypersetup{
  pdftitle={The Laboratory as a World Model: An Agentic Physical AI Platform for Science},
  pdfauthor={LabOS Team}
}

\input{sections/abstract}

\begin{document}
\pagestyle{plain}
\maketitle

\input{sections/introduction}
\input{sections/method}

\input{sections/results}
\input{sections/conclusion}

\newpage
\input{sections/authors}

\section*{Acknowledgements}
We thank Yujie Tao, Jaewan Jang, Lihan Shi, Adahm Ali, Keziah Chang, and Yubin Lin (Princeton University), as well as Huiyuan Lyu and Jatin Palvai (University of California, San Francisco), for contributing the experimental recordings.

We are grateful to Haoyi Duan (Princeton University) and Peize Sun for insightful discussions on robot learning and operation.

We also thank the Zeineh Lab at Stanford University, Dr. Yixin Wang, Professor Jianghong Rao, and Dr. Zhen Xiao for their assistance with scientific instrumentation.
We thank Pooja Narendra and Michael Chickering (Acelegen), as well as Dr. Xiaotong Wang (Stanford University), for their support with scientific equipment.

\newpage

\input{main.bbl}
\clearpage
\appendix
\input{sections/appendix}

\end{document}

%% file: sections/abstract.tex
\abstract{

Laboratory protocols specify what should happen, but the evidence of what happened is often split across video recordings, instrument logs and experimental readouts.
Here we introduce \ourmethod{}, a physical AI platform that links these records to instrument control and robotic manipulation.
Instrument telemetry and standard operating procedures ground the \ontology{} in recorded events.
Multimodal recordings and telemetry capture the laboratory scene, hand and object motion, and instrument state in a dynamic 4D world model.
Agents act through \physicalide{}, which combines instrument computer use and sim-to-real robotic manipulation.
We evaluated \ourmethod{} on two public reconstruction benchmarks, 153 tasks spanning instrument software and simulated manipulation, and an end-to-end PCR workflow on laboratory hardware.
\ourmethod{} reduced furniture reconstruction error by 10.8\% versus single-pass GPT-6.3 Astra on HARMONY300 and hand--object motion deviation by 79.5\% versus HOPformer on ARCTIC.
Across 104 instrument software tasks, \physicalide{} raised mean scores by 8.26 points for GPT-6.2 Astra and 15.39 points for Qwen 3.8 27B while reducing GPT-6.2 Astra's mean cost per task by 20.5\%.
Practice raised GPT-6.3 Astra's success rate from 73.5\% to 86.7\% across 49 simulated manipulation tasks, four refined skills transferred to laboratory hardware, and simulator calibration reduced median absolute peak-force error by 90.4\% in replay experiments.
Finally, \ourmethod{} autonomously performed PCR and gel electrophoresis starting from prepared tubes, reducing human hands-on time from 49 minutes to zero and producing bands near the expected 700~bp position in both sample lanes, consistent with manual execution.
}

%% file: sections/introduction.tex
\section{Introduction}

Scientific progress depends on researchers sharing both their findings and the experimental expertise behind them.
Much of this expertise develops as researchers handle materials, operate instruments and adapt procedures in response to what they observe.
The decisions they make and the observations that inform them often go unrecorded~\cite{collins1974teaset,skowronek2026multimodal}.
Preserving this knowledge would allow each experiment to contribute to a shared body of expertise that scientists and artificial intelligence (AI) agents could draw on across laboratories.

\begin{figure}[!t]
\centering
\includegraphics[width=\linewidth]{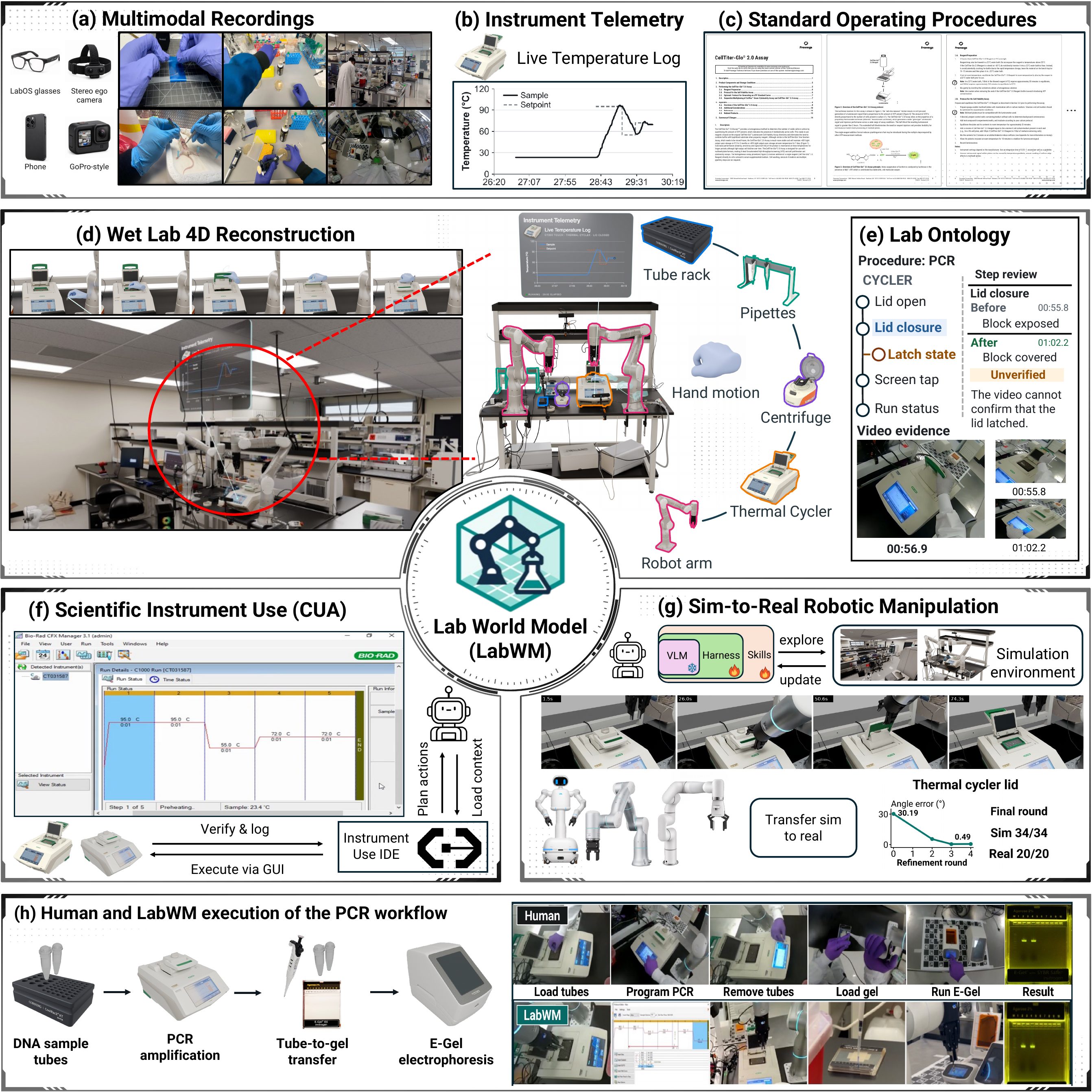}
\caption{\textbf{\ourmethod{} connects laboratory observations to experimental execution.}
\textbf{(a--c)} Multimodal recordings capture experimental actions, instrument telemetry tracks changes in instrument state, and standard operating procedures specify the intended workflow.
\textbf{(d)} Five frames show the reconstructed hand loading tubes into the thermal cycler, closing the lid, pressing the handle and turning the knob. The red circle locates the workstation in the reconstructed laboratory. The enlarged view shows the hand trajectory, color-coded instruments and instrument telemetry.
\textbf{(e)} The \ontology{} links protocol steps to recorded events and distinguishes verified outcomes from unresolved states.
Together, the reconstruction and the \ontology{} form the lab brain that guides agents through \physicalide{}.
\textbf{(f)} A computer-use agent operates instrument software and verifies the resulting settings.
\textbf{(g)} Agents refine robotic skills in simulation before transferring them to laboratory hardware.
The images show a simulated lid-opening task.
The inset tracks lid-angle error across refinement rounds and reports final-round successes in simulation (34/34) and on hardware (20/20).
\textbf{(h)} Aligned frames compare a human operator (top) and LabWM (bottom) performing the same end-to-end PCR workflow. The columns show tube loading, PCR programming, tube removal, gel loading, E-Gel electrophoresis and the final gel readout.}
\label{fig:agentic-lab-overview}
\end{figure}

Two lines of research have shaped how AI systems observe and act in the laboratory (Supplementary Fig.~\ref{fig:labwm-foundations}).
Experimental autonomy has progressed from automated chemical analysis~\cite{skeggs1957automatic} and robotic scientists~\cite{king2004functional,king2009automation} to self-driving laboratories~\cite{burger2020mobile} and large language model agents capable of planning and executing experiments~\cite{boiko2023autonomous}, with recent systems such as Qumus extending these capabilities to embodied scientific experimentation~\cite{shi2026qumus}.
In parallel, digital twins~\cite{glaessgen2012digital}, learned world models~\cite{ha2018world} and neural 3D reconstruction~\cite{mildenhall2020nerf,kerbl2023gaussian} have advanced the representation of physical environments and their dynamics.
More recently, multimodal AI systems such as LabOS have enabled agents to observe laboratory experiments as they unfold, compare observed actions with protocols and guide researchers in real time~\cite{cong2025labos}.
Spatial reconstruction methods further enable the recovery of laboratory environments from video~\cite{huang2026labworld}, while protocol compilers and integrated automation platforms support verifiable operations across instruments~\cite{li2026labcompiler,wu2026autodna,zou2026wetlab}.
A shared, evolving model of the laboratory could connect what agents observe during an experiment to the actions they take next (Fig.~\ref{fig:agentic-lab-overview}).

While AI agents can increasingly plan and execute experiments, the evidence needed to verify their actions often remains scattered across protocols, recordings and instrument logs.
To determine whether a result can inform the next experiment, an agent must understand how each action changed the laboratory and whether those changes matched the intended procedure~\cite{wang2026feal}.
A laboratory world model brings these records together by integrating four complementary elements: physical states, experimental procedures, physical dynamics and supporting evidence~\cite{fu2026agentic}.
Beyond tracking changes within individual experiments, such a model can evolve across experiments as new evidence informs its representation of laboratory procedures, physical dynamics and executable skills.
We develop this principle through the \ontology{} and propose a framework in which the world model and robotic skills improve together through physical experimentation.

Here we introduce a Physical AI platform that bridges laboratory perception and experimental execution through a dynamic 4D \textbf{laboratory world model} (\ourmethod{}).
The platform comprises two interconnected layers (Fig.~\ref{fig:agentic-lab-overview}).
The world modeling layer reconstructs the laboratory in 3D and tracks its state over time.
In the physical execution layer, \ourmethod{} serves as the lab brain, helping agents choose actions and verify that their effects match the protocol.

\ourmethod{} integrates multimodal recordings, instrument telemetry and standard operating procedures (SOPs) to model both the intended workflow and its physical execution (Fig.~\ref{fig:agentic-lab-overview}a--c).
We reconstruct the 3D scene from images and track hand and object motion in video.
Aligning these trajectories with time-stamped instrument readings yields a 4D reconstruction of the experiment (Fig.~\ref{fig:agentic-lab-overview}d).
During ontology construction, agents align SOP steps with instrument events and recorded actions.
The resulting \ontology{} links each step to its preconditions, expected effects and supporting evidence (Fig.~\ref{fig:agentic-lab-overview}e).
Together, the reconstruction and the \ontology{} help agents trace sample lineage across instruments~\cite{neil2018tracking}, detect deviations and check readiness for the next step.

The two modules of \physicalide{} connect the lab brain to experimental execution.
The instrument computer-use agent (CUA) configures instruments through software and checks settings against the protocol (Fig.~\ref{fig:agentic-lab-overview}f).
The sim-to-real robotic manipulation module lets agents develop and test skills in simulation before transferring them to physical robots (Fig.~\ref{fig:agentic-lab-overview}g).
Feedback from supervised trials helps agents refine both the skills and the simulation.
Agents could also coordinate robots and instruments, detect execution failures and assess whether recovery requires human intervention.

We first evaluated how faithfully \ourmethod{} reconstructed static scenes and hand--object interactions.
On HARMONY300, \ourmethod{} reduced furniture reconstruction error by 10.8\% and improved visual fidelity in 294 of 295 comparable rooms relative to GPT-6.3 Astra (Section~\ref{sec:results-scene}).
On ARCTIC, \ourmethod{} reduced hand--object motion deviation during contact by 79.5\% relative to HOPformer (Section~\ref{sec:results-motion}).

We next assessed how accurately and efficiently agents operated instrument software.
Across 104 tasks, \physicalide{} raised mean scores by 8.26 points for GPT-6.2 Astra and 15.39 points for Qwen 3.8 27B.
For GPT-6.2 Astra, cost and time per task also fell by about 20\% (Section~\ref{sec:results-device-c}).

We then tested whether robotic skills learned in simulation transferred to laboratory hardware.
Across 49 simulated manipulation tasks, practice raised GPT-6.3 Astra's success rate from 73.5\% to 86.7\% (Section~\ref{sec:results-physical}).
The robot performed all four refined skills on hardware, and simulator calibration reduced median absolute peak-force error by 90.4\% in separate replay tests (Section~\ref{sec:bench-sim-to-real}).

Finally, we compared robotic and manual execution of a polymerase chain reaction (PCR) workflow from prepared tubes through gel electrophoresis (Fig.~\ref{fig:agentic-lab-overview}h).
With \ourmethod{}, mean hands-on time fell from 49 minutes to zero per run.
\ourmethod{} produced a resolved DNA ladder and bands near the expected 700~bp position in both sample lanes, consistent with manual execution (Fig.~\ref{fig:end-to-end-gels}).

%% file: sections/method.tex
\section{Methods}

Given a protocol and partial observations of an experiment, our goal is to reconstruct the laboratory state over time and use it to guide and verify each subsequent action (Fig.~\ref{fig:agentic-lab-overview}).
We first describe the multimodal recordings, instrument telemetry and SOPs used by \ourmethod{} (Section~\ref{sec:laboratory_recordings}).
We then describe how the Lab World Model links the \ontology{} to a 4D reconstruction of the laboratory (Section~\ref{sec:lab-world-model}).
Finally, we describe how \physicalide{} uses this model to execute experiments through instrument control by computer-use agents (CUAs) and sim-to-real robotic manipulation (Section~\ref{sec:physical-ide}).

\ifdim\dimexpr\pagegoal-\pagetotal\relax<4\baselineskip\newpage\fi
\subsection{Multimodal Recordings}
\label{sec:laboratory_recordings}

A laboratory world model must capture how the state of an experiment changes as researchers act.
Consider a plate that moves between two instruments.
Although each instrument may log its own operation, neither log necessarily identifies the sample transferred between them.
We use egocentric video and lab images to document the handoff (Section~\ref{sec:egocentric-video}).
We align the video with instrument telemetry to relate these observations to the steps in the SOP (Section~\ref{sec:instrument-telemetry}).

\subsubsection{Egocentric Video and Lab Images}
\label{sec:egocentric-video}

\begin{figure}[!t]
    \centering
    \includegraphics[
        width=\textwidth,
    ]{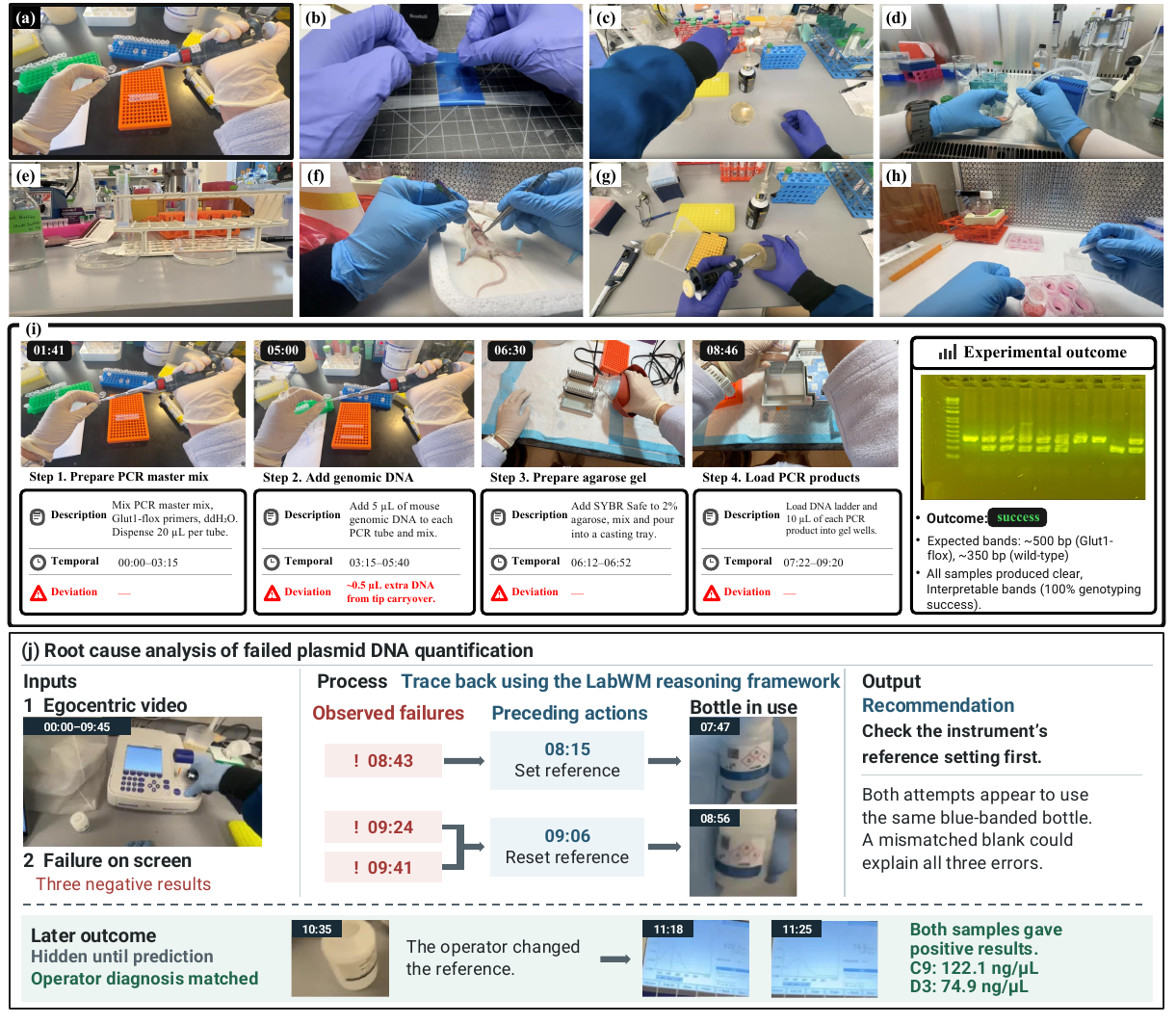}
    \caption{\textbf{Representative experimental recordings, workflow annotation and root cause analysis.}
    \textbf{(a--h)} Egocentric recordings captured using LabOS~\cite{cong2025labos} across eight laboratory activities: PCR master mix preparation, white graphite exfoliation, flame-assisted post-transformation preparation, mammalian cell culture, Ni-NTA protein purification, animal tissue handling, bacterial plating and multiwell spleen tissue handling.
    \textbf{(i)} Structured annotations of a mouse Glut1-flox genotyping workflow capture procedural descriptions, temporal boundaries, deviations and the experimental outcome.
    \textbf{(j)} Root cause analysis as a use case for \ourmethod{}. An offline video analysis following the LabWM reasoning framework traced three negative plasmid DNA concentration readings to the instrument's reference setting. The suspected reference error agreed with the operator's diagnosis, and both samples yielded positive readings after the reference was changed.}
    \label{fig:laboratory_workflows}
\end{figure}

We use LabOS~\cite{cong2025labos} to collect multimodal recordings of laboratory experiments (Fig.~\ref{fig:laboratory_workflows}). Still images capture the layout of the workspace, while egocentric video shows how researchers handle materials and operate instruments. We group the recordings by experimental workflow, divide each workflow into procedural steps and identify the individual actions within each step.

For each action, we mark its start and end times in the video, describe what the operator did and identify the objects and instruments involved. We annotate visible deviations from the protocol and failures at the point where they occur. At the workflow level, we link the annotated sequence to the experimental outcome. For example, the lower portion of Fig.~\ref{fig:laboratory_workflows} expands the recording in panel~(a). The timeline marks when the operator added the DNA sample, and the gel image documents the outcome of the run.

\subsubsection{Instrument Telemetry and Standard Operating Procedures}
\label{sec:instrument-telemetry}

SOPs specify the expected effect of each step, while instrument telemetry records events and measurements during execution.
For example, the thermal cycler in Fig.~\ref{fig:agentic-lab-overview}b logs both the temperature setpoint and the sample temperature over time.
We link these records to SOP steps in the \ontology{} to compare expected and observed instrument states.
To build the 4D world model, we use instrument identifiers and timestamps to align the same telemetry with the action intervals annotated in the video.
This alignment links the moment the operator loads the cycler in the video to the start of the run in the instrument log.
Attributing the run to a particular sample also requires a record linking that sample to the tube loaded into the cycler.

\subsection{Lab World Model}
\label{sec:lab-world-model}

Digital twins represent the state of physical systems, while learned world models capture how that state changes over time.
A laboratory world model must also relate observed changes to the intended effects of experimental actions.
We construct the \ontology{} by linking each SOP step to evidence from instrument telemetry and multimodal recordings (Fig.~\ref{fig:ontology}, Section~\ref{sec:ontology}).
From a single room image, \ourmethod{} reconstructs individual objects (Fig.~\ref{fig:reconstruction}(a)) and assembles them into an editable 3D scene (Fig.~\ref{fig:reconstruction}(b), Section~\ref{sec:scene-reconstruction}).
From egocentric video, it estimates hand and object poses in each frame and refines their trajectories across the video (Fig.~\ref{fig:reconstruction}(c), Section~\ref{sec:motion-reconstruction}).
We align these trajectories with instrument telemetry to compare observed changes in the 4D reconstruction with the effects specified in the \ontology{}.

\ifdim\dimexpr\pagegoal-\pagetotal\relax<4\baselineskip\newpage\fi
\subsubsection{\ontology{} Construction}
\label{sec:ontology}

\begin{figure}[!t]
  \centering
  \setlength{\unitlength}{\dimexpr\textwidth/777\relax}
  \captionsetup[subfigure]{hypcap=true}
  \newcommand{\ontologypanel}[3]{%
    \put(#1,#2){\setcaptionsubtype\phantomcaption\label{fig:ontology-#3}}}
  \begin{picture}(777,290)
    \put(0,0){\includegraphics[width=\textwidth]{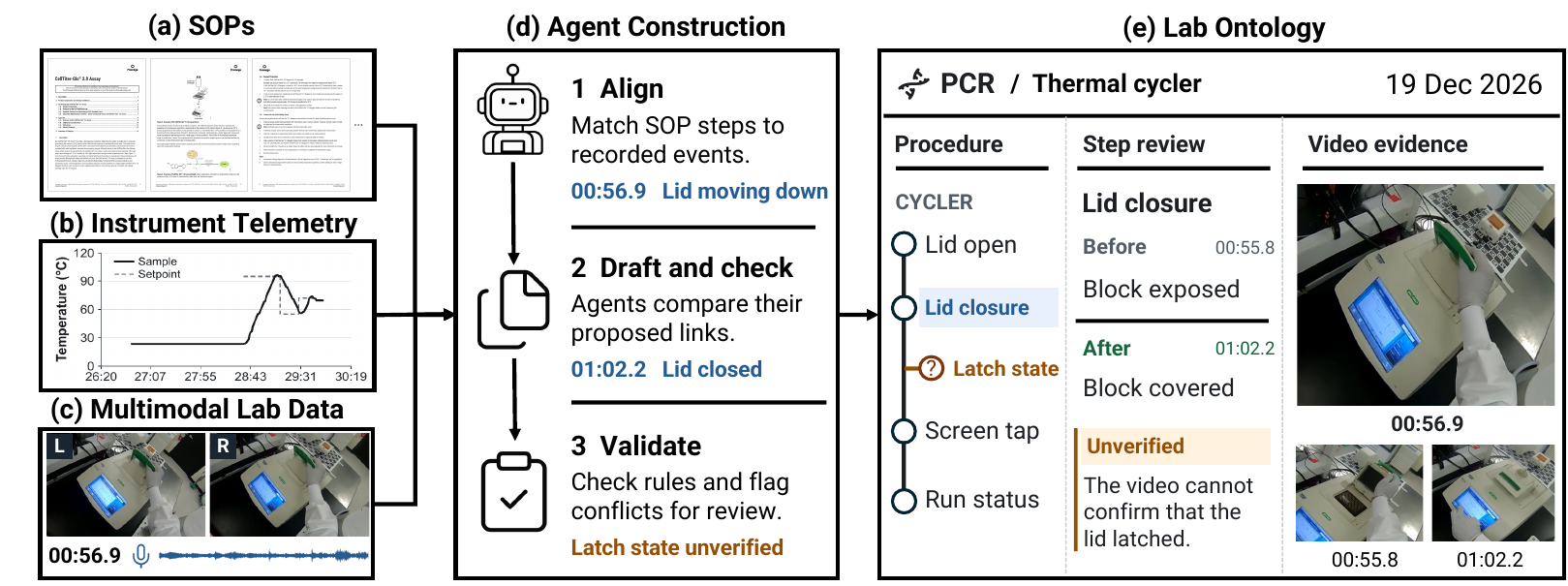}}
    \ontologypanel{73}{284}{sops}
    \ontologypanel{25}{186}{telemetry}
    \ontologypanel{25}{94}{recordings}
    \ontologypanel{251}{284}{construction}
    \ontologypanel{557}{284}{output}
  \end{picture}
  \caption{\textbf{Ontology Construction.}
  \textbf{(\subref*{fig:ontology-sops})} SOPs, \textbf{(\subref*{fig:ontology-telemetry})} instrument telemetry and \textbf{(\subref*{fig:ontology-recordings})} multimodal recordings provide the inputs.
  \textbf{(\subref*{fig:ontology-construction})} Agents draft and check links between steps and events.
  A validator flags conflicts for expert review.
  \textbf{(\subref*{fig:ontology-output})} The \ontology{} links lid closure to video evidence while the latch state remains unverified.}
  \label{fig:ontology}
\end{figure}

Laboratory workflow systems, protocol compilers and semantic knowledge graphs provide structured representations of experimental procedures~\cite{fei2024alabos,li2026labcompiler,schachner2026federated}.
However, an instrument log can confirm that a run ended without establishing whether the instrument reached the target specified in the protocol.
To check what happened at each step, we introduce the \ontology{}, a graph that connects laboratory actions to their expected effects and the evidence needed to verify them (Fig.~\ref{fig:ontology}).
The SOP specifies the preconditions and expected effects of each step (Fig.~\ref{fig:ontology-sops}).
Instrument telemetry records changes in instrument state (Fig.~\ref{fig:ontology-telemetry}), while multimodal recordings capture how operators handle materials and interact with instruments (Fig.~\ref{fig:ontology-recordings}). Linking experimental outcomes to preceding actions provides a basis for root cause analysis. In an offline video analysis following the LabWM reasoning framework, three negative plasmid DNA concentration measurements were traced to the instrument's reference setting (Fig.~\ref{fig:laboratory_workflows}j). The suspected reference error agreed with the operator's diagnosis, and both samples yielded positive readings after the reference was changed.

Ontology construction proceeds in three stages (Fig.~\ref{fig:ontology-construction}).
First, \ourmethod{} aligns each SOP step with time-stamped instrument events and recorded actions~\cite{schachner2026federated,skowronek2026multimodal}.
For example, the model matches the lid closure step to a sequence of frames in the thermal cycler recording.
The heating block is exposed at 00:55.8.
At 00:56.9, the operator is lowering the lid, which covers the block by 01:02.2.

Next, one agent drafts the graph, citing the source records for each link between a protocol step and a recorded event.
A second agent checks each link against the same records without seeing the first agent's rationale.
We use different language models for drafting and review because language models tend to favor their own output~\cite{panickssery2024evaluators}.
The agents then compare their proposals to identify disagreements about which events correspond to each step.

Finally, a validator checks the graph against the schema, verifies each step's preconditions and requires evidence for every entity and relationship.
It flags conflicts for expert review and rejects cycles unless the SOP specifies repetition~\cite{fei2024alabos,kim2024llmcompiler,seminara2024taskgraph}.
We select the valid graph that accounts for the largest fraction of source records.
As protocols change or new evidence arrives, we revisit only the affected statements.

The resulting \ontology{} has three layers.
The semantic layer describes operators, instruments, materials and their observable states.
In Fig.~\ref{fig:ontology-output}, the thermal cycler lid is initially open.
The kinetic layer specifies permissions, preconditions and expected effects~\cite{fikes1971strips} and links each step to possible deviations, failures and outcomes.
Here, closing the lid should cover the exposed heating block.
The evidence layer links each statement to an SOP passage, a time-stamped instrument record or a recording segment.
The video frames before and after lid closure confirm that the lid covered the block.
The latch state remains unverified because the video does not show whether the latch engaged.

An agent checks authorization and preconditions before acting, then compares observed and expected effects to flag possible deviations.
After a failure, researchers can trace earlier deviations and assess which explanations fit the evidence~\cite{pearl2009causality,vesely1981faulttree}.
Across runs, the frequency, detectability and cost of each deviation help researchers prioritize additional checks.
Telemetry can also reveal steps missing from the SOP.

\begin{figure}[!t]
  \centering
  \includegraphics[width=\linewidth]{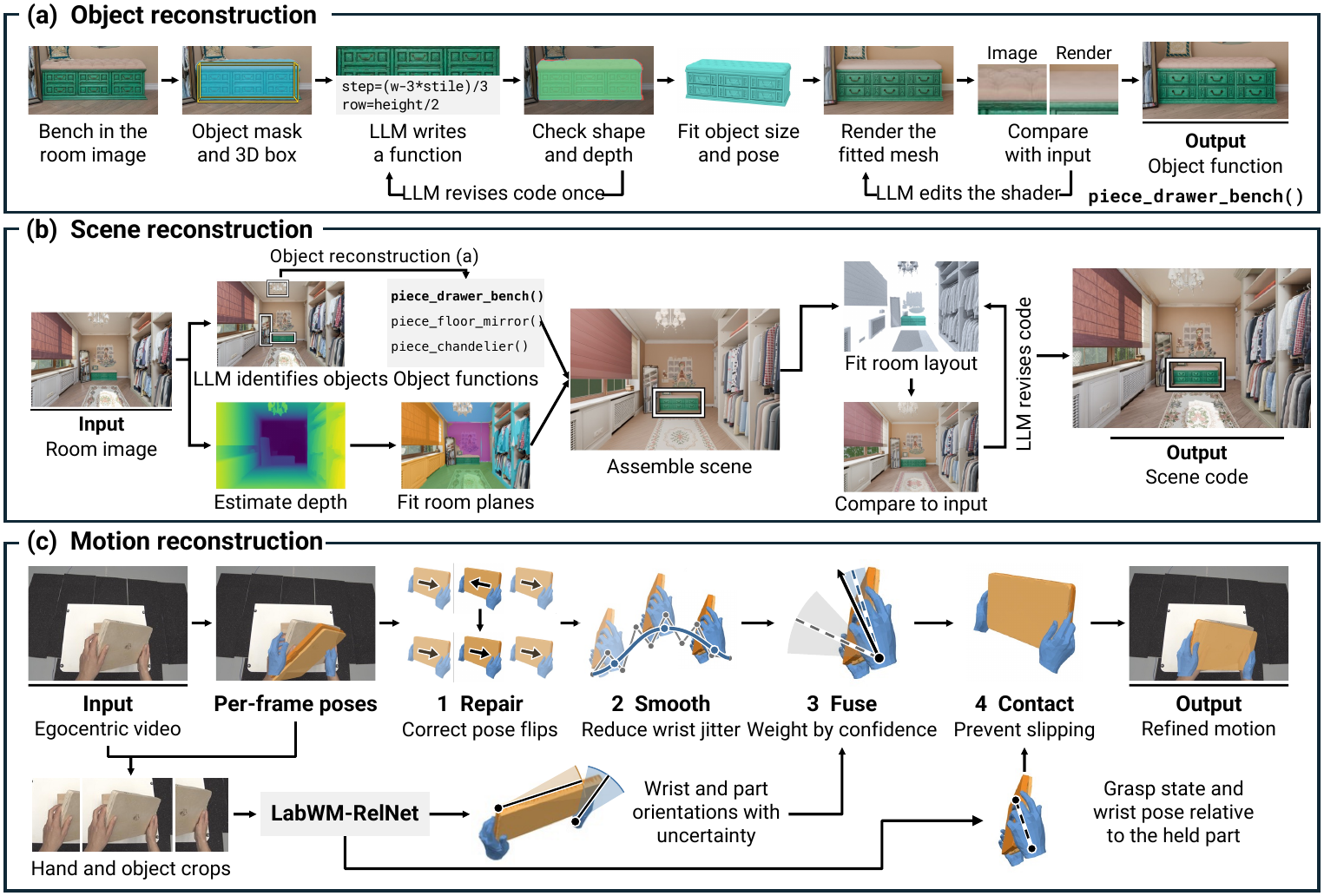}
  \caption{\textbf{Object, scene and motion reconstruction.}
  \textbf{(a)} Object reconstruction. The LLM generates a procedural object function from the image, mask and oriented 3D box. Silhouette and depth comparisons guide geometry refinement, and render comparisons guide material refinement.
  \textbf{(b)} Scene reconstruction. The LLM identifies objects while metric depth estimates provide the room planes. The object functions from (a) are assembled into a common scene, and the layout and appearance are refined by comparing the rendering with the input image.
  \textbf{(c)} Motion reconstruction. From egocentric video, \ourmethod{} corrects pose flips, smooths motion, fuses orientation estimates weighted by uncertainty and enforces hand--object contact. The hand-to-part relation network (\ourmethod{}-RelNet) estimates wrist and part orientations, grasp states and relative wrist poses from hand and object crops. The refined motion recovers the two-handed grasp on the notebook.}
  \label{fig:reconstruction}
\end{figure}

\newcommand{\scenePipelineRef}{Fig.~\ref{fig:reconstruction}(a,b)}
\newcommand{\motionPipelineRef}{Fig.~\ref{fig:reconstruction}(c)}
\input{sections/scene_reconstruction}

\ifdim\dimexpr\pagegoal-\pagetotal\relax<4\baselineskip\newpage\fi
\input{sections/motion_reconstruction}

\ifdim\dimexpr\pagegoal-\pagetotal\relax<4\baselineskip\newpage\fi
\subsection{\physicalide{}}
\label{sec:physical-ide}

\physicalide{} is the unified experimental execution environment of \ourmethod{}. It integrates two modules, instrument CUA (Section~\ref{sec:instrument-cua}) and sim-to-real robotic manipulation (Section~\ref{sec:sim-to-real}).
Both components use the 4D world model to check the current laboratory state before acting and to verify the outcome of each step.

A workflow specifies the sequence of operations, the device used for each operation and the transfers between successive operations.
A person or a robot can perform each transfer.
Some devices require only \dc{} through a GUI or API, while others require \dr{} and may also require software control.

Researchers can connect instrument and action nodes in Lab Canvas or edit the same workflow in Python.
Both views share a validator and an execution engine.

\subsubsection{Instrument CUA}
\label{sec:instrument-cua}

\begin{figure}[!t]
  \centering
  \includegraphics[width=\linewidth]{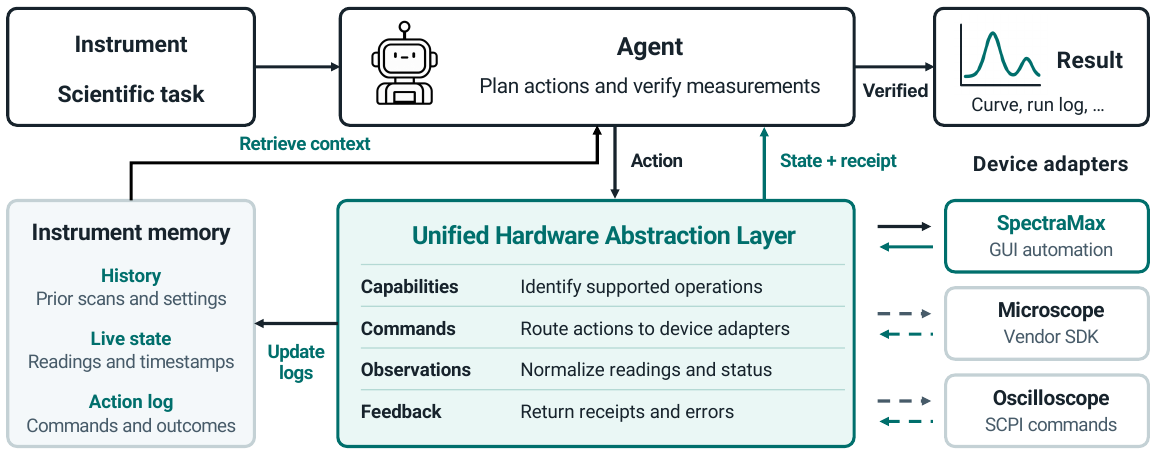}
  \caption{\textbf{Scientific instrument control in \physicalide{}.}
  The computer-use agent retrieves the instrument state and run history before choosing an action.
  A unified hardware abstraction layer routes the command to a device adapter and returns the observed state and an execution receipt.
  The solid arrows illustrate GUI control of a SpectraMax plate reader. Dashed arrows illustrate alternative interfaces for a microscope and an oscilloscope.}
  \label{fig:instrument-cua}
\end{figure}

The instrument CUA module of \physicalide{} uses Memory-Guided Instrument Control (LabWM-MIC) to check whether a software action produced the intended change (Fig.~\ref{fig:instrument-cua}).
Before acting, the agent retrieves prior settings, timestamped readings and the outcomes of earlier commands from instrument memory.
It uses these records and the expected effect specified in the \ontology{} to decide what to change and what to verify.

A unified hardware abstraction layer lists the operations supported by each instrument and routes commands to the corresponding device adapter.
The adapter executes each command through a GUI or API and returns an execution receipt and the resulting instrument state.
The agent checks the observed state or saved output against the expected effect before proceeding.
It records the command, readings, screenshots and outputs in instrument memory so that subsequent steps can refer to the verified settings.

\input{sections/sim_to_real}

%% file: sections/scene_reconstruction.tex
\subsubsection{Scene Reconstruction}
\label{sec:scene-reconstruction}

A textured mesh or radiance field can reproduce a room's appearance~\cite{mildenhall2020nerf,kerbl2023gaussian}.
To let a robot move individual objects in simulation, \ourmethod{} represents each one as a separate function in the scene code generated from a single room image (\scenePipelineRef{}).

\paragraph{Object reconstruction.}
For each object, we fit an oriented 3D box to the points recovered from its mask~\cite{sr_ravi2024sam2} and estimated depth (Fig.~\ref{fig:reconstruction}(a)).
Given the image, mask and box, an LLM agent writes a function that builds the object's parts from geometric primitives or shaped profiles.
The function also assigns materials that control each part's color, roughness and reflectance.

We compare the rendered silhouette and depth with the mask and depth map to check the geometry.
The LLM uses any discrepancies to revise the code once before we fit the object's size and pose.
For the bench generated by \texttt{piece\_drawer\_bench()}, a later shader edit reproduces the seat's quilting.

\paragraph{Scene reconstruction.}
The same image also reveals how the objects are arranged in the room (Fig.~\ref{fig:reconstruction}(b)).
While the LLM identifies the objects, \ourmethod{} estimates camera parameters and metric depth~\cite{sr_lin2025da3}.
We use this depth map to fit both the object boxes and the planes of the floor, walls and ceiling.

The scene code calls each function to place its object relative to these planes in a shared metric frame with the openings, lights and camera.
After the initial revision, we fit the camera, layout, object sizes and poses to the masks and depth, penalizing intersections and unsupported objects.

With geometry fixed, we retain only material and lighting changes that improve the match to the image.
In four subsequent rounds, the LLM compares the rendering with the input and revises the room shell, lighting or materials while keeping furniture geometry fixed.
The shader edit that restores the quilting in Fig.~\ref{fig:reconstruction}(a) is part of this refinement.
We retain the last valid version of the scene code without consulting benchmark scores.
The resulting code lets us export geometry and render new views with procedural materials.

To simulate how instrument parts move, we also use additional views and manufacturer specifications to model joint types, axes, anchors and limits, as well as mass and friction.

%% file: sections/motion_reconstruction.tex
\subsubsection{Motion Reconstruction}
\label{sec:motion-reconstruction}

A pose estimator such as HOPformer~\cite{mr_bansal2026hopformer} recovers both hand poses, the object pose and its joint angles in each frame of calibrated egocentric video.
These estimates can break contact during a grasp.
In \motionPipelineRef{}, for example, HOPformer tilts the notebook away from the left hand.

\textit{\ourmethod{}-RelNet.}
We train a separate hand-to-part relation network on the ARCTIC training split~\cite{mr_fan2023arctic}.
Its DINOv2 backbone~\cite{mr_oquab2023dinov2} extracts features from hand and object crops in each frame.
From these features, the network predicts the orientation of each wrist and object part along with its uncertainty.
It also predicts each hand's grasp state and the wrist pose relative to the held part.

\textit{Trajectory refinement.}
\ourmethod{} refines the trajectories across the video without reference annotations.
We first correct brief flips in object orientation (\textbf{Repair}) and reduce jitter in the wrist and object trajectories (\textbf{Smooth}).
\ourmethod{} then combines the initial orientations with the network's predictions, giving greater weight to estimates with lower uncertainty (\textbf{Fuse}).
The predicted grasp states identify when each hand holds a part.
During each grasp, \ourmethod{} uses the relative wrist poses to adjust both trajectories together and prevent slipping (\textbf{Contact}).

This refinement restores the two-handed grasp in \motionPipelineRef{}.
We can replay the motion to check expected effects in the \ontology{} (Section~\ref{sec:ontology}) or use it for policy training (Section~\ref{sec:sim-to-real}).

%% file: sections/sim_to_real.tex
\subsubsection{Sim-to-Real Robotic Manipulation}
\label{sec:sim-to-real}

\begin{figure}[!t]
  \centering
  \includegraphics[width=\linewidth]{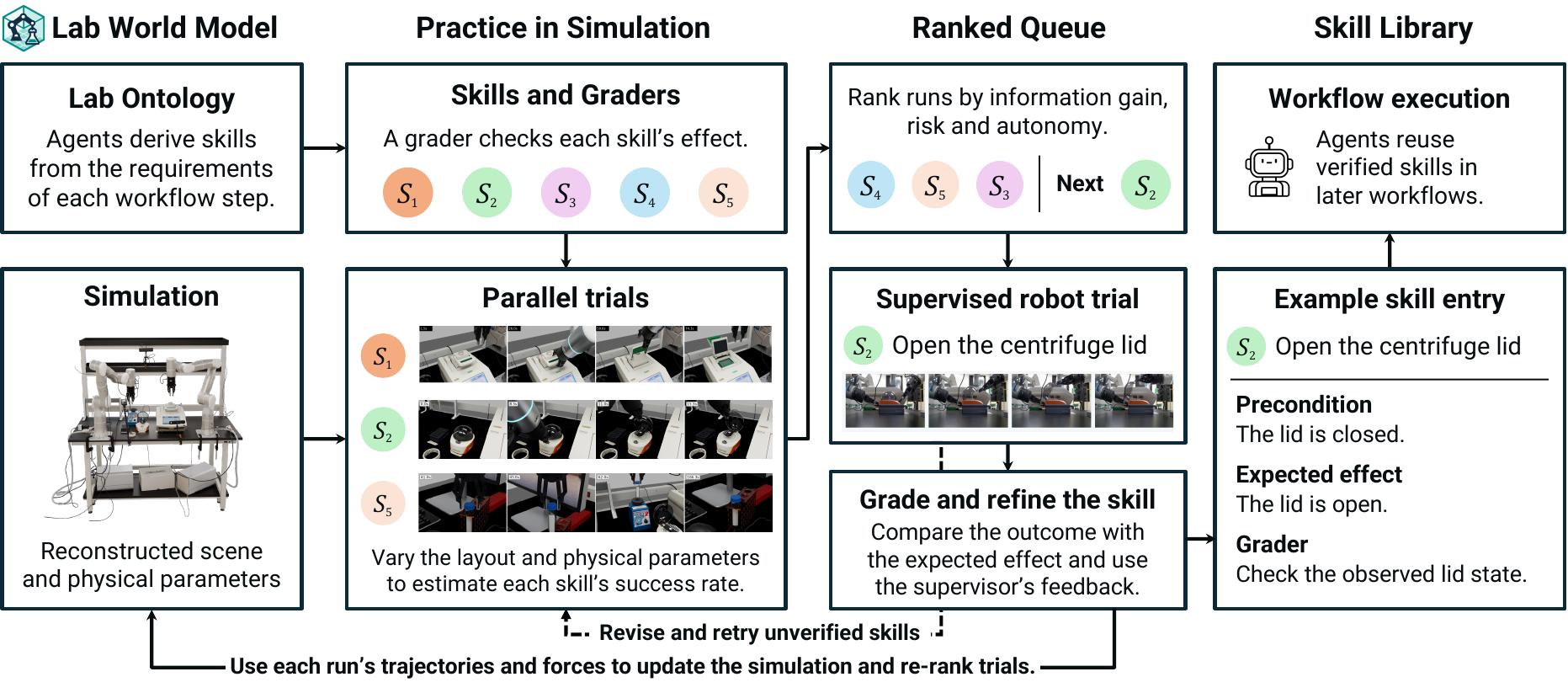}
  \caption{\textbf{Sim-to-real transfer with \ourmethod{}-ACE.}
  The queue selects skill $S_2$ for a supervised robot trial. The grader checks whether the centrifuge lid changes from closed to open. The solid return path shows how measurements update the simulation. The dashed path returns unverified skills to simulated practice.}
  \label{fig:sim-to-real}
\end{figure}

\begin{figure}[!t]
  \centering
  \includegraphics[width=\linewidth]{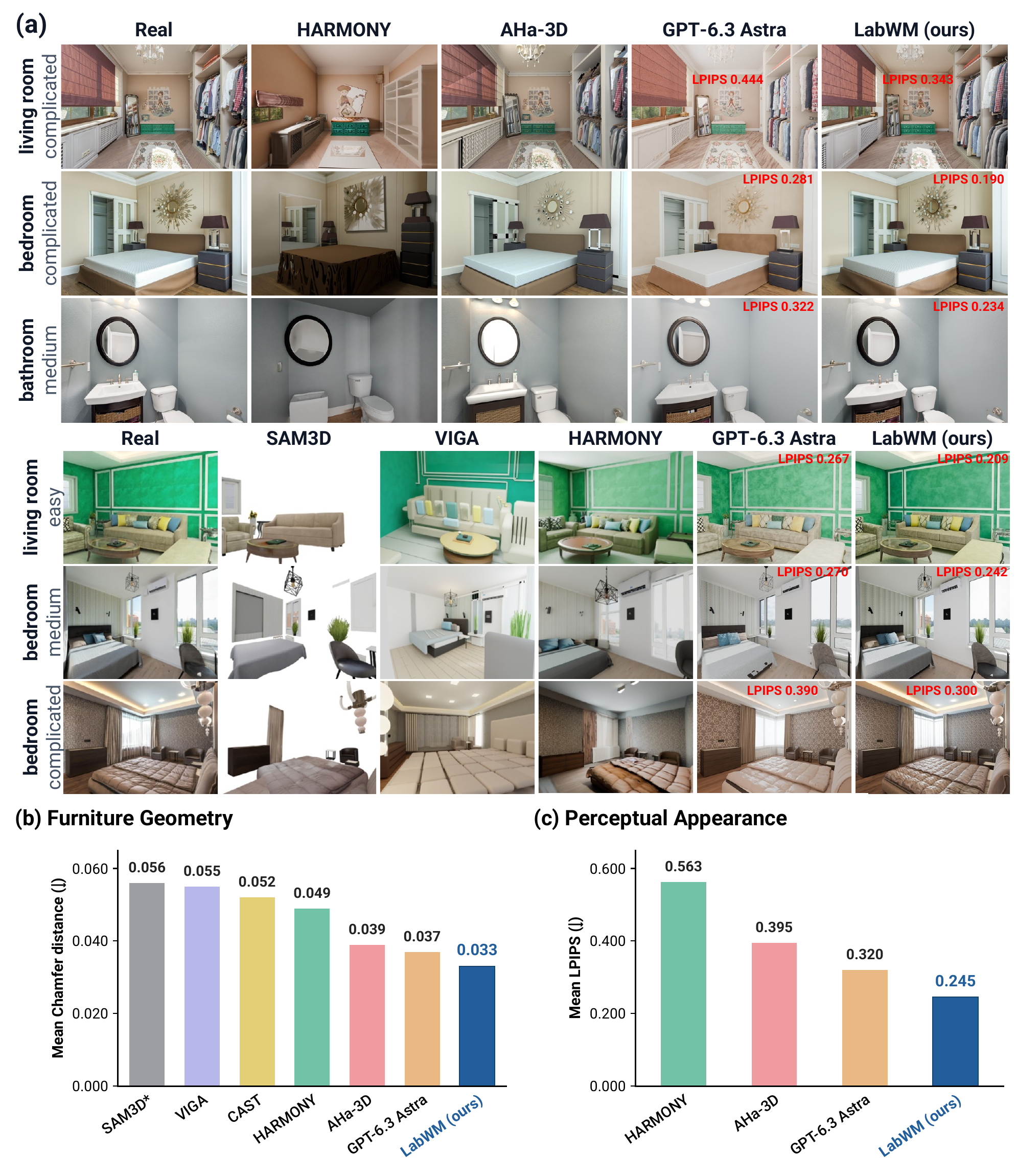}
  \caption{\textbf{Single-view scene reconstruction on HARMONY300.}
  \textbf{(a)} The upper and lower groups show different rooms selected by AHa-3D and HARMONY~\cite{sr_sun2026harmony}, respectively. The available baselines therefore differ between the two sets.
  Both the single-pass baseline and \ourmethod{} use GPT-6.3 Astra at maximum reasoning effort.
  \textbf{(b)} Mean Chamfer distance measures the discrepancy between reconstructed and reference furniture surfaces in the 100 easy rooms. SAM3D uses HARMONY masks.
  \textbf{(c)} Mean LPIPS measures perceptual similarity to the input across all 300 rooms.
  Lower values indicate closer agreement in both panels. We omit methods without reported scores for the corresponding metric.}
  \label{fig:scene-rooms}
\end{figure}

The sim-to-real robotic manipulation module of \physicalide{} uses Lab World Model Agentic Co-evolution (\ourmethod{}-ACE) to refine robot skills and calibrate the simulation (Fig.~\ref{fig:sim-to-real}).
Agents use the \ontology{} to identify the skills required for each workflow step.
Each skill has a grader that checks whether the observed outcome matches the expected effect.
Agents develop most skills directly in simulation; a skill can also start from an optional prior, such as a movement designed by the supervisor or a teleoperated trajectory, which agents then make robust and general in simulation.
Agents estimate each skill's success rate in parallel simulations with different layouts and physical parameters.
They rank candidate robot trials by expected information gain, risk of failure and potential to reduce human intervention.

Under human supervision, the robot executes the next trial in the queue.
Agents compare the recorded trajectories and contact forces with the simulated predictions.
They use discrepancies to recalibrate the simulation and update trial priorities.
Only skills verified on hardware enter the skill library for reuse in later workflows.
For failed trials, agents use the grader's assessment and the supervisor's feedback to revise the skill.
They test the revised skill in the updated simulation (Appendix~\ref{app:sim-to-real}).

%% file: sections/results.tex
\section{Results}
\label{sec:results}

We first evaluate how accurately \ourmethod{} reconstructs scenes (Section~\ref{sec:results-scene}) and hand--object motion (Section~\ref{sec:results-motion}).
We then evaluate the instrument CUA module of \physicalide{} on instrument software tasks (Section~\ref{sec:results-device-c}).
We next describe the robotic manipulation benchmark (Section~\ref{sec:results-physical}), examine skill refinement during simulation practice and report transfer to laboratory hardware (Section~\ref{sec:bench-sim-to-real}).
Finally, we compare robotic and manual execution of an end-to-end PCR workflow (Section~\ref{sec:bench-pipeline}).

\subsection{Scene Reconstruction}
\label{sec:results-scene}
\label{sec:bench-4d-reconstruction}

A single view of a furnished room leaves parts of many objects hidden. To assess how well \ourmethod{} recovers their geometry and appearance, we use the official HARMONY300 evaluator~\cite{sr_sun2026harmony} on 300 rooms spanning three difficulty levels. For the 100 easy rooms with hidden reference geometry, we report Chamfer distance and F-scores at thresholds of 0.1, 0.01 and 0.001. The references include only furniture, so we exclude architectural elements and wall decorations using four fixed rules developed on 12 easy rooms.

For all 300 rooms, we compare the rendered view with the input image using N-CLIP (one minus the cosine similarity of CLIP embeddings~\cite{sr_radford2021clip}), PL (mean squared pixel error) and LPIPS~\cite{sr_zhang2018lpips}. All language-model stages use GPT-6.3 Astra through Codex at maximum reasoning effort without network access. To isolate the contribution of reconstruction and refinement, we also ask the same model, with the same harness and reasoning effort, to generate a scene in one pass from the image alone, without measurements, rendering or feedback.

\ourmethod{} reconstructed furniture geometry more accurately than AHa-3D~\cite{sr_xu2026aha3d} and produced views that more closely matched the input images (Table~\ref{tab:scene-harmony300}).
With the foundation model and harness held fixed, \ourmethod{} reduced mean LPIPS by 23\% relative to single-pass generation.
Of the 295 rooms for which the baseline produced a valid scene, 294 had lower LPIPS with \ourmethod{}.

The bedroom example in Fig.~\ref{fig:scene-rooms}a illustrates the difference in surface detail. The single-pass baseline produced a smooth bedspread, whereas \ourmethod{} reproduced the texture of the fabric.

These benchmarks evaluate static geometry and appearance. For instruments with moving parts, we use additional views and manufacturer specifications to model joint axes and limits (Section~\ref{sec:scene-reconstruction}).

\subsection{Motion Reconstruction}
\label{sec:results-motion}

A reconstruction can place the hand and object close to their reference poses yet still show the hand slipping during a grasp. We test whether joint refinement preserves contact on 34 ARCTIC validation sequences using the official evaluator~\cite{mr_fan2023arctic}. We train \ourmethod{}-RelNet on the training subjects and use the validation split for both tuning and evaluation. We refine HOPformer's predictions~\cite{mr_bansal2026hopformer} using its hand crops based on projected reference joints. To test whether the gains depend on the initial estimator, we repeat the refinement with JointTransformer~\cite{mr_fan2024benchmarks} under identical settings. We use published scores for the remaining methods.

Two measures distinguish errors in contact location from apparent slip during a grasp (Table~\ref{tab:motion-arctic}).
Contact deviation measures the distance to the intended contact point.
Motion deviation measures the difference between hand and object displacements during contact.

Joint refinement reduced contact deviation for both HOPformer and JointTransformer.
For JointTransformer, mean contact deviation fell from 35.0 to 26.8\,mm.

\begin{figure}[!t]
  \centering
  \includegraphics[width=\linewidth]{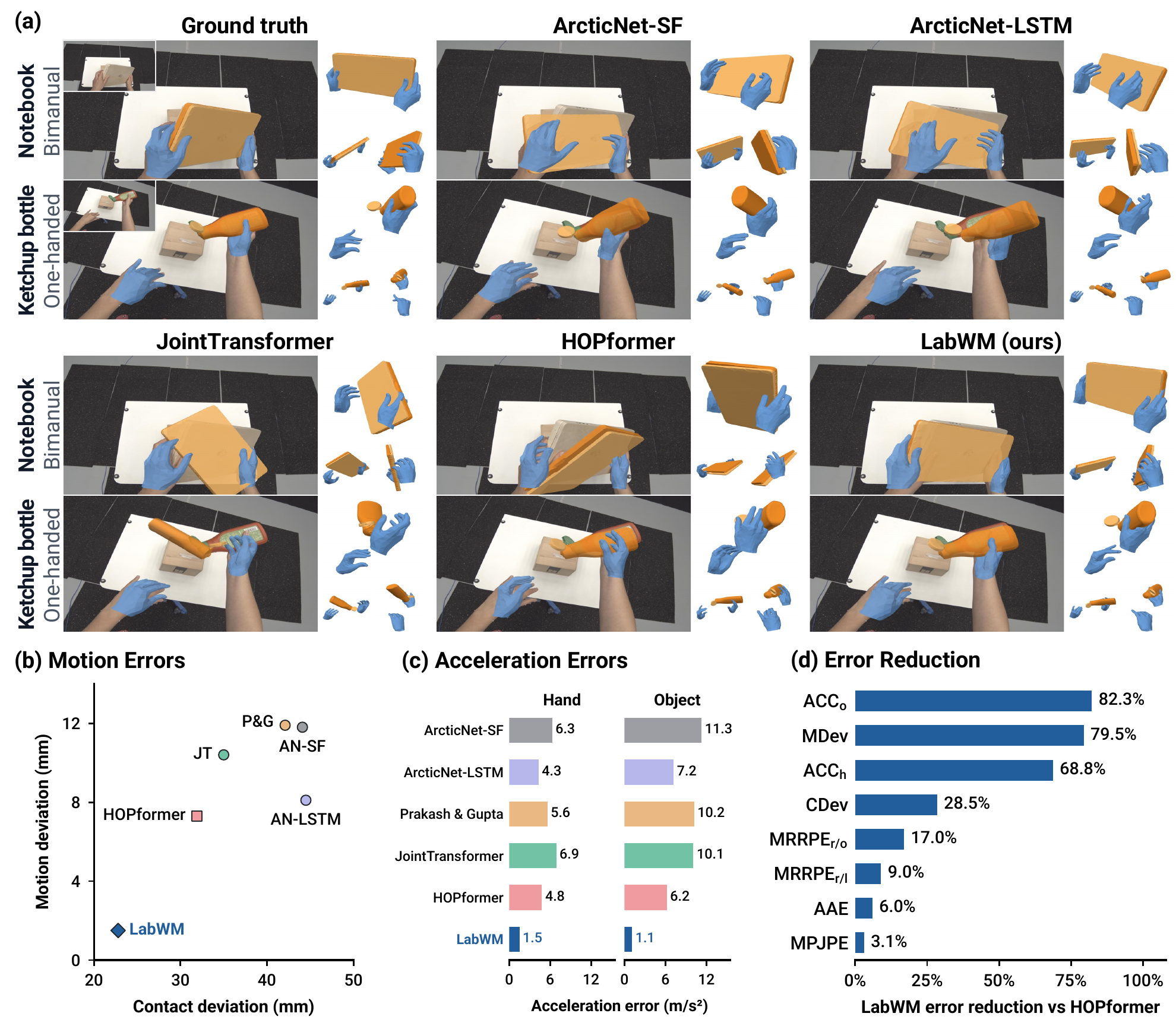}
  \caption{\textbf{Hand and object reconstruction on ARCTIC.}
  \textbf{(a)} Image overlays and alternative views show the reconstructed hands (blue) and objects (orange). \ourmethod{} places the two hands on opposite edges of the notebook and aligns the right hand with the body of the ketchup bottle.
  \textbf{(b)} Each point shows one method's mean contact and motion deviations across 34 validation sequences. Points closer to the lower left indicate more accurate contact and more consistent motion.
  \textbf{(c)} The paired charts compare hand and object acceleration errors across six methods. \ourmethod{} has the lowest mean error for both.
  \textbf{(d)} Bars show the percentage reduction in each error relative to HOPformer. The largest reduction was in object acceleration error.}
  \label{fig:motion-arctic}
\end{figure}

With HOPformer, the main benefit of refinement was more consistent motion during contact (Fig.~\ref{fig:motion-arctic}).
Motion deviation fell by 79.5\%, compared with a 3.1\% reduction in mean hand joint position error.

\ifdim\dimexpr\pagegoal-\pagetotal\relax<8\baselineskip\newpage\fi
\subsection{Scientific Instrument Use}
\label{sec:results-device-c}
\label{sec:bench-device-c}
\label{app:cua-tasks}
\label{app:cua-metrics}

We compare six baseline agents and two \physicalide{} configurations on all 104 tasks across the seven instrument groups listed in Appendix~\ref{app:cua} (Table~\ref{tab:cua-instruments}). The tasks range from configuring instrument software to acquiring and analyzing data. Each baseline agent uses its native harness. Both \physicalide{} configurations use the instrument CUA module to operate each instrument through its GUI or API.

Each agent receives the same task instructions, initial software state, time limit and action budget. An independent grader applies the same criteria to each agent by checking the final settings or reopening the saved output.

\begin{figure}[!t]
    \centering
    \includegraphics[width=0.90\linewidth]{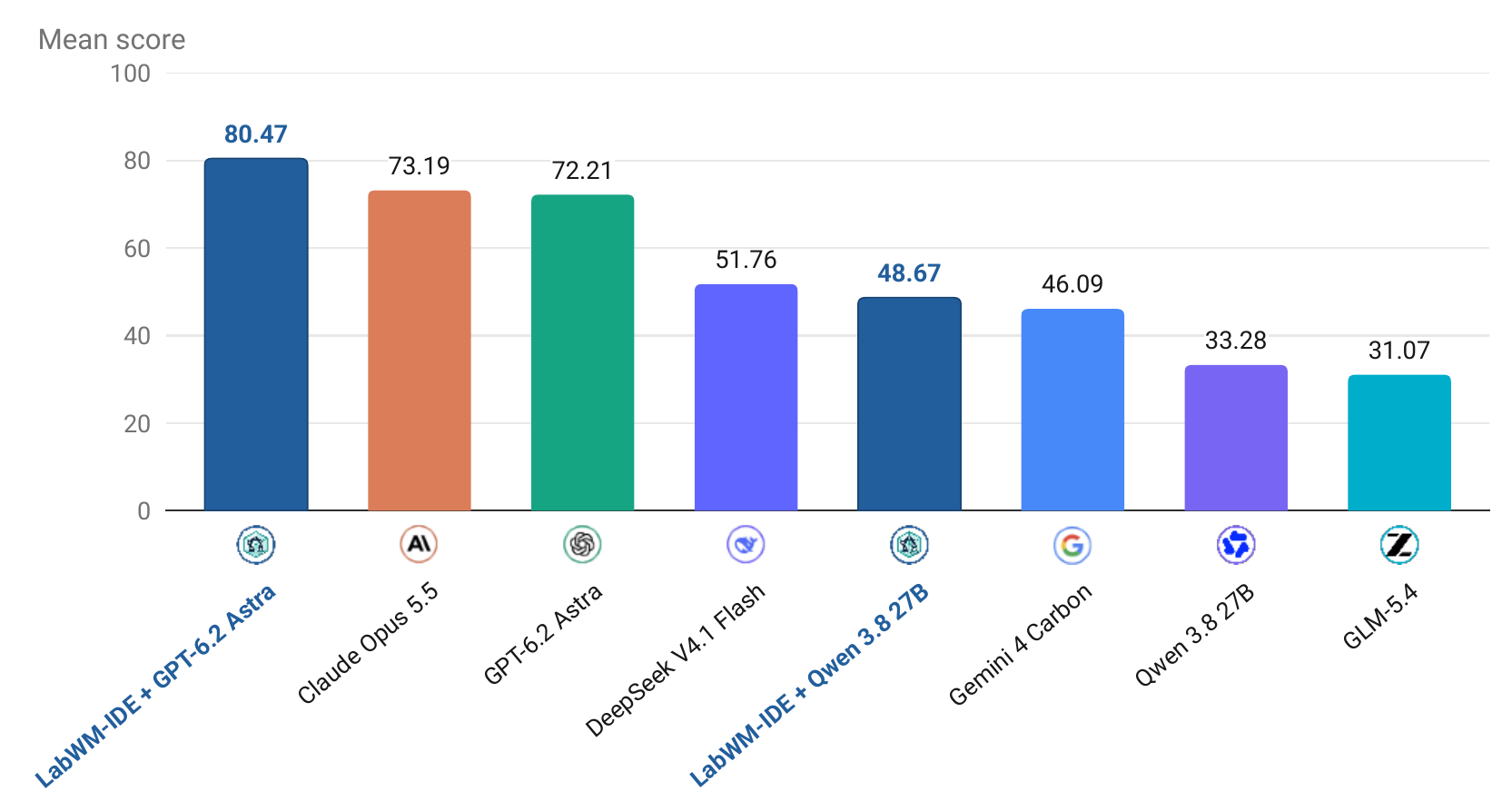}
    \caption{\textbf{Mean task scores across all seven instrument groups.} Each bar shows the mean score over the 104 tasks in the Scientific CUA Bench (Table~\ref{tab:cua-instruments}). Dark blue bars mark the two configurations using the instrument CUA module of \physicalide{}.}
    \label{fig:cua-benchmark}
\end{figure}

Claude Opus 5.5 had the highest mean score among the six baseline agents (Fig.~\ref{fig:cua-benchmark}). With the instrument CUA module, GPT-6.2 Astra achieved the highest mean score overall (Table~\ref{tab:benchmark-overview}).
Integrating the instrument CUA module of \physicalide{} improved the mean scores of both GPT-6.2 Astra and Qwen 3.8 27B by 8.26 and 15.39 points, respectively. With GPT-6.2 Astra, it also reduced mean cost and execution time per task.

\begin{table}[!t]
\centering
\caption{\textbf{Score, cost and execution time across all seven instrument groups.} Each row reports per-task means over the 104 tasks in the Scientific CUA Bench (Table~\ref{tab:cua-instruments}). The final two rows show GPT-6.2 Astra and Qwen 3.8 27B using the instrument CUA module of \physicalide{}. Gray text identifies the agent harness.}
\label{tab:benchmark-overview}
\begingroup
\footnotesize
\setlength{\tabcolsep}{3pt}
\renewcommand{\arraystretch}{1.15}
\begin{tabular*}{\linewidth}{@{\extracolsep{\fill}}lrrr@{}}
\toprule
\multirow{2}{*}{\benchmarkbold{Model / System}} & \benchmarkbold{Score} $\uparrow$ & \benchmarkbold{Cost} $\downarrow$ & \benchmarkbold{Time} $\downarrow$ \\
& (0--100) & (USD/task) & (s/task) \\
\midrule
\modellogo{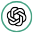}\benchmarkbold{GPT-6.2 Astra} \textcolor{gray}{OpenAI CUA} & 72.21 & 0.4687 & 134.9 \\
\midrule
\modellogo{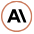}\benchmarkbold{Claude Opus 5.5} \textcolor{gray}{Claude Code} & 73.19 & 0.6090 & 129.7 \\
\midrule
\modellogo{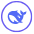}\benchmarkbold{DeepSeek V4.1 Flash} \textcolor{gray}{Claude Code} & 51.76 & 0.0254 & 356.4 \\
\midrule
\modellogo{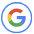}\benchmarkbold{Gemini 4 Carbon} \textcolor{gray}{BrowserAgent} & 46.09 & 0.2393 & 144.6 \\
\midrule
\modellogo{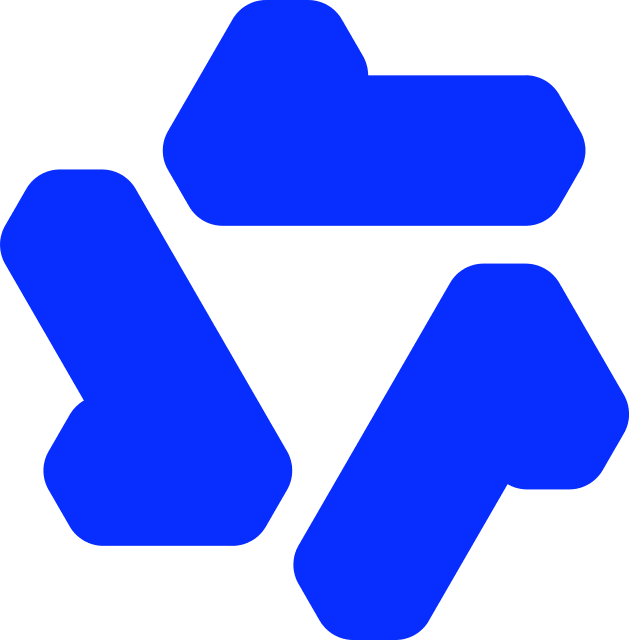}\benchmarkbold{Qwen 3.8 27B} \textcolor{gray}{Qwen-Agent} & 33.28 & 0.0218 & 92.5 \\
\midrule
\modellogo{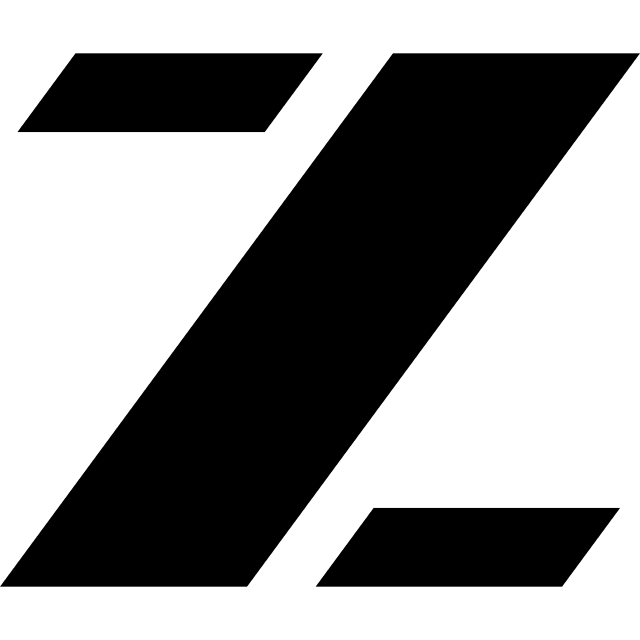}\benchmarkbold{GLM-5.4} \textcolor{gray}{GLM-V PC} & 31.07 & 0.0514 & 36.4 \\
\midrule
\raisebox{-0.22em}{\includegraphics[height=1.25em]{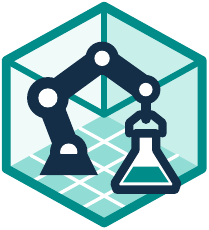}}\hspace{0.35em}\benchmarkbold{\physicalide{} + GPT-6.2 Astra} \textcolor{gray}{OpenAI CUA} & \benchmarkbold{80.47} & 0.3724 & 108.2 \\
\midrule
\raisebox{-0.22em}{\includegraphics[height=1.25em]{assets/branding/vela.pdf}}\hspace{0.35em}\benchmarkbold{\physicalide{} + Qwen 3.8 27B} \textcolor{gray}{Qwen-Agent} & 48.67 & 0.0562 & 97.4 \\
\bottomrule
\end{tabular*}
\endgroup
\end{table}

\begin{figure}[!t]
  \centering
  \includegraphics[width=\linewidth]{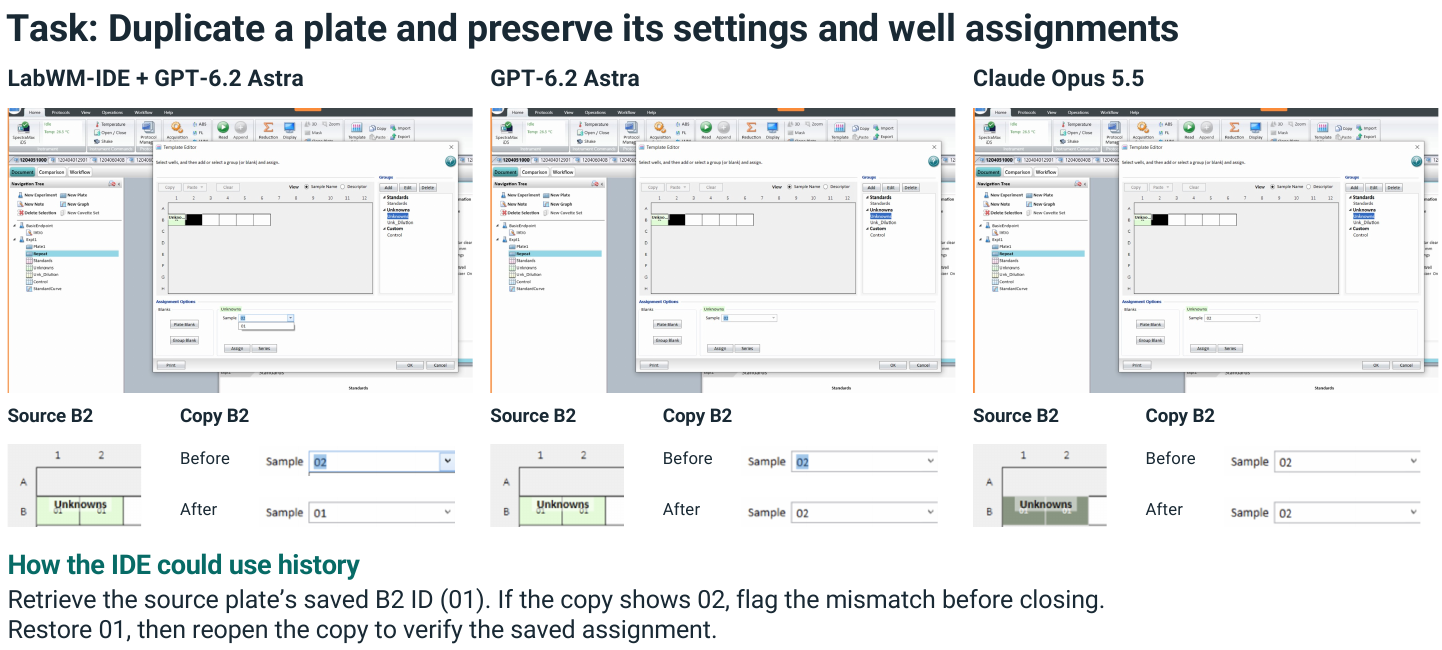}
  \caption{\textbf{Preserving sample identity during plate duplication in SoftMax Pro.}
  The three columns show GPT-6.2 Astra with \physicalide{} (left), GPT-6.2 Astra alone (centre) and Claude Opus 5.5 (right).
  Below each screenshot, the enlarged fields show the source identifier for well B2 and the corresponding entry in the copy before and after editing.
  The bottom panel illustrates how the IDE could use the source plate's saved identifier to flag a mismatch and verify the correction after reopening the copy.}
  \label{fig:cua-plate-copy}
\end{figure}

\FloatBarrier
\noindent
In a SoftMax Pro task, agents had to duplicate a plate while preserving its acquisition settings and sample assignments (Fig.~\ref{fig:cua-plate-copy}).
The copy initially showed sample \texttt{02} in well B2, although the source plate specified \texttt{01}.
Only GPT-6.2 Astra with \physicalide{} restored the original identifier. GPT-6.2 Astra without the IDE and Claude Opus 5.5 both kept \texttt{02}.
To detect such errors, \physicalide{} could retrieve the saved well assignments from instrument memory and compare them with the copy before the agent closes the editor.

\FloatBarrier

\subsection{Lab Robo Manipulation}
\label{sec:bench-device-r}
\label{sec:results-physical}

Opening a lid, moving a sample holder or pressing a physical button requires an agent to act on the instrument itself. To assess the robotic manipulation module of \physicalide{}, we evaluate 49 tasks across six instrument groups in simulation. Some tasks combine physical actions with software control. Each method is evaluated on four trials per task, and a trial succeeds when all target states are reached within tolerance.

The agents operate in a closed loop using camera views and robot feedback. The zero-shot agents start each evaluation from the task specification. LabWM-ACE uses GPT-6.3 Astra at maximum reasoning effort and gives the agent the skill acquired through up to 16 simulation practice episodes per task. Comparing this configuration with the same model without practice isolates the contribution of prior experience.

\begin{table}[!t]
\centering
\caption{\textbf{Lab Robo Manipulation Bench in simulation.} The table reports success rates (\%). Each method is evaluated on 196 trials across 49 tasks with vision input. All models use maximum reasoning effort. Bold values indicate the highest success rate in each row.}
\label{tab:robo-by-instrument}
\begingroup
\footnotesize
\setlength{\tabcolsep}{3pt}
\renewcommand{\arraystretch}{1.14}
\resizebox{\linewidth}{!}{%
\begin{tabular}{@{}lccccc@{}}
\toprule
\benchmarkbold{Suite} & \benchmarkbold{Tasks} &
\shortstack{\raisebox{-0.22em}{\includegraphics[height=1.25em]{assets/branding/vela.pdf}}\hspace{0.3em}\benchmarkbold{LabWM-ACE}\\GPT-6.3 Astra (max)\\practice $\leq$16x} &
\shortstack{\modellogo{openai}\benchmarkbold{GPT-6.3 Astra}\\(max)\\zero-shot} &
\shortstack{\modellogo{claude}\benchmarkbold{Claude Opus 5.6}\\(max)\\zero-shot} &
\shortstack{\modellogo{openai}\benchmarkbold{GPT-6.2 Sol}\\(max)\\zero-shot} \\
\midrule
Thermal cycler & 10 & \benchmarkbold{90.0} & \benchmarkbold{90.0} & 65.0 & 35.0 \\
Centrifuge & 10 & \benchmarkbold{85.0} & 65.0 & 62.5 & 22.5 \\
Vortex mixer & 7 & \benchmarkbold{92.9} & \benchmarkbold{92.9} & 75.0 & 67.9 \\
E-Gel & 8 & \benchmarkbold{100.0} & 75.0 & 56.2 & 34.4 \\
Pipette & 5 & \benchmarkbold{100.0} & 90.0 & 80.0 & 70.0 \\
Racks and strips & 9 & \benchmarkbold{61.1} & 38.9 & 41.7 & 19.4 \\
\midrule
\benchmarkbold{All tasks} & 49 & \benchmarkbold{86.7} & 73.5 & 61.7 & 37.8 \\
\bottomrule
\end{tabular}%
}
\endgroup
\end{table}

LabWM-ACE achieves the highest overall success rate (86.7\%), improving on the same zero-shot model by 13.3 percentage points (95\% confidence interval 4.1 to 23.0; Table~\ref{tab:robo-by-instrument}). Practice yields its largest gains on E-Gel and rack manipulation. Success rates are equal on the vortex mixer and the thermal cycler.

\subsection{Simulation Practice and Sim-to-Real Transfer}
\label{sec:bench-sim-to-real}

\begin{figure}[!t]
    \centering
    \includegraphics[width=\linewidth]{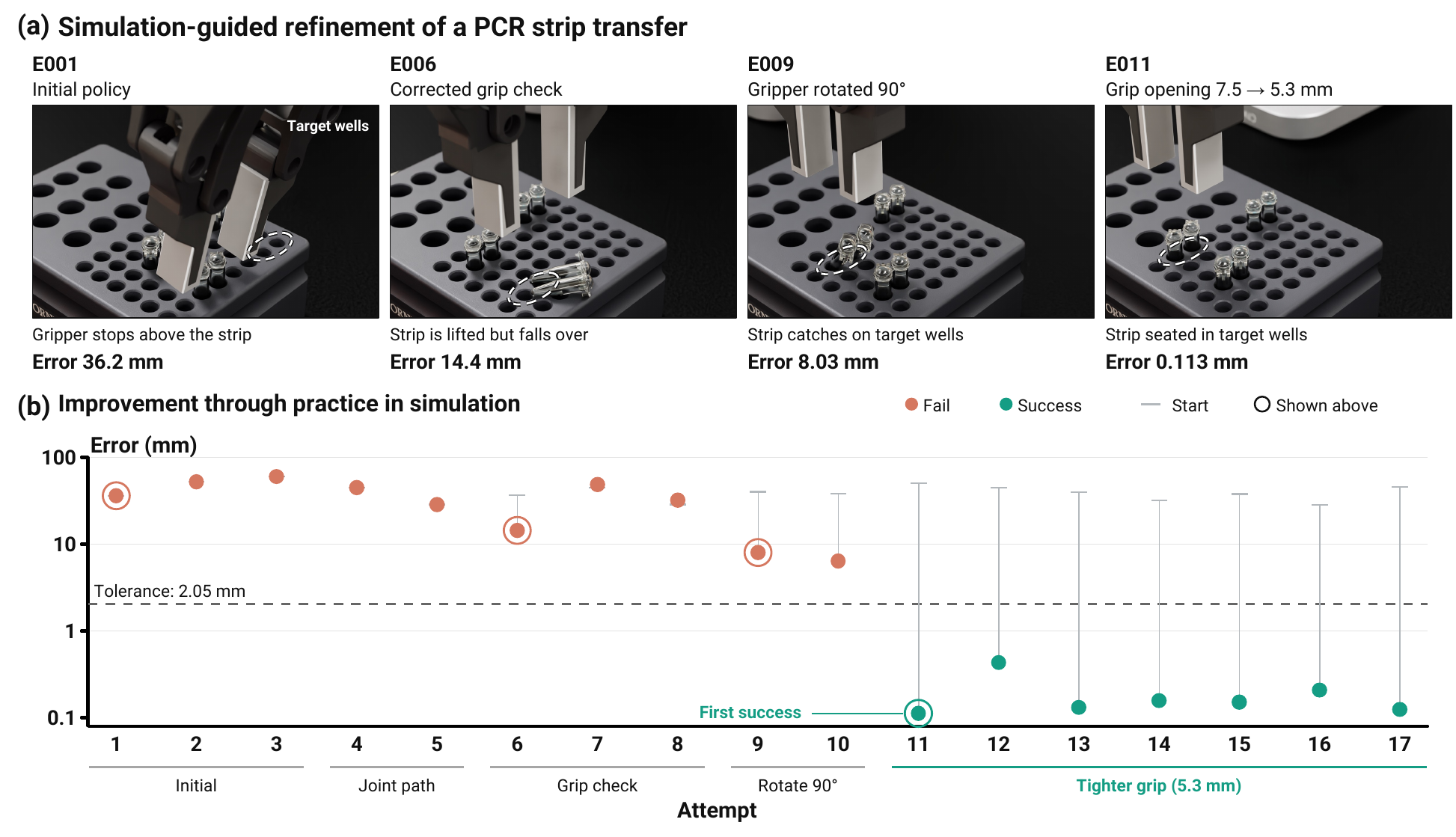}
    \caption{\textbf{Autonomous skill refinement through simulation practice.} \textbf{(a)} Representative outcomes from four attempts to move a two-tube PCR strip between wells of a cooling rack. The agent revises the grip verification, gripper orientation and commanded opening in response to observed failures. White dashed outlines identify the target wells. \textbf{(b)} Placement error across 17 practice attempts, ordered by request. Error is the larger of the two tube-tip distances to their target seated positions, plotted on a logarithmic scale. Gray markers show initial error, orange and green points show final errors for failed and successful attempts, respectively, and rings identify the attempts in (a). The dashed line denotes the 2.05~mm geometric tolerance bound. Success is determined by the full simulator grader.}
    \label{fig:sim2real-practice}
\end{figure}

We first examine how simulation practice improves robotic skills before deployment. In a representative PCR strip transfer task (Fig.~\ref{fig:sim2real-practice}), LabWM-ACE used GPT-6.3 Astra at maximum reasoning effort to revise its control program from camera observations and robot feedback without human intervention. This example comes from an earlier run that allowed up to 32 practice episodes per task. In the initial attempts, the gripper stopped above the strip. Revising the joint-space trajectory and grip verification enabled pickup, but the strip slipped during transfer. Rotating the gripper by $90^\circ$ and reducing its commanded opening to 5.3~mm allowed the robot to seat both tubes in the target wells. The first ten practice attempts failed, whereas the final program succeeded in all seven subsequent simulated scenes. This progression illustrates how agents can diagnose and correct contact-rich manipulation failures during simulation practice.

\begin{figure}[!t]
    \centering
    \includegraphics[width=\linewidth]{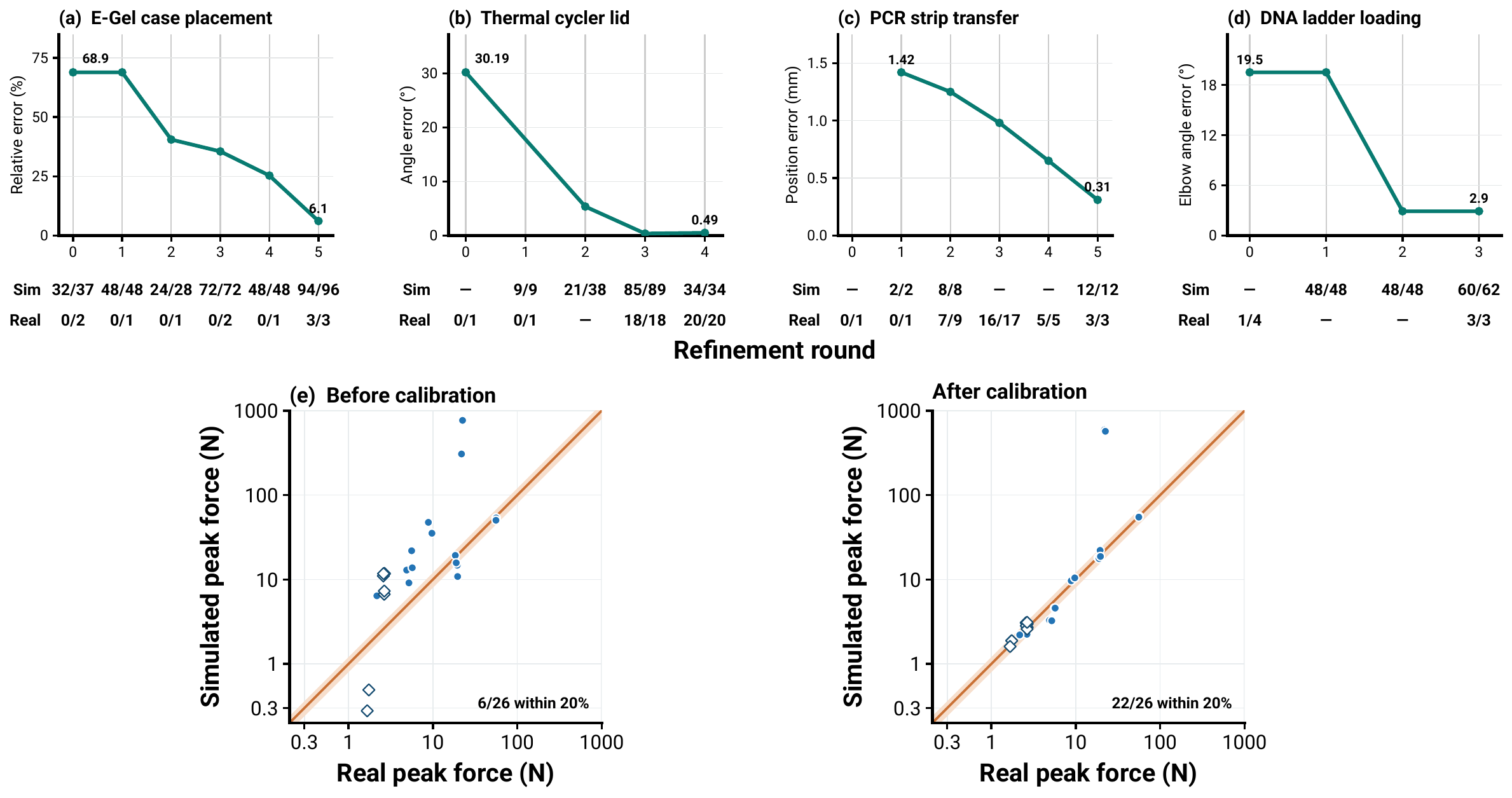}
    \caption{\textbf{Skill refinement and peak-force calibration on laboratory hardware.}
    \textbf{Top row (a)--(d).} Each curve tracks the discrepancy between simulation and hardware across refinement rounds. The panels show mean relative error for E-Gel case placement (a), mean lid and handle angle error for thermal cycler manipulation (b), mean position error for PCR strip transfer (c), and elbow angle error for DNA ladder loading (d). Sim and Real counts give successful attempts over total attempts in each round. A dash indicates an unreported count.
    \textbf{Bottom row (e).} Simulated peak force is plotted against measured peak force for the same 26 measurements before calibration (left) and after calibration (right). Circles denote cycler-lid movements and open diamonds denote strip transfers. Both axes use the same logarithmic scale. The diagonal marks equal force. The shaded band contains measurements within $\pm20\%$ of the measured force, including 6 of 26 before calibration and 22 of 26 after calibration.}
    \label{fig:sim2real-hardware}
\end{figure}

We next examined transfer to hardware across four laboratory skills. During refinement, discrepancies observed on the robot informed updates to the task models and control programs. High rehearsal success could precede hardware failure. For example, the robot failed to seat the E-Gel case in a round with 48 successful rehearsals out of 48 (Fig.~\ref{fig:sim2real-hardware}a). After further refinement, all three hardware attempts succeeded in the last round shown. A later, faster case-placement program succeeded in 10 of 14 attempts.

The revised skills also completed thermal cycler lid manipulation, PCR strip transfer and DNA ladder loading on hardware (Fig.~\ref{fig:sim2real-hardware}b--d). For ladder loading, modeling elbow sag exposed a reach limit in rehearsal and guided a change in arm posture. The robot completed all three subsequent ladder-loading trials, compared with one of four earlier trials. Across skills, both simulator parameters and control programs changed between rounds, and the rehearsal conditions and trial counts varied.

In a separate physics-engine replay analysis, calibration reduced the median absolute peak-force error from 5.63 to 0.54~N across 26 paired measurements (Fig.~\ref{fig:sim2real-hardware}e). Error decreased in 25 pairs and increased for the earlier lid-opening push. This comparison measures agreement with recorded forces and includes trajectories used for calibration.

\subsection{End-to-End PCR Workflow}
\label{sec:bench-pipeline}

\begin{figure}[!t]
\centering
\includegraphics[width=\linewidth]{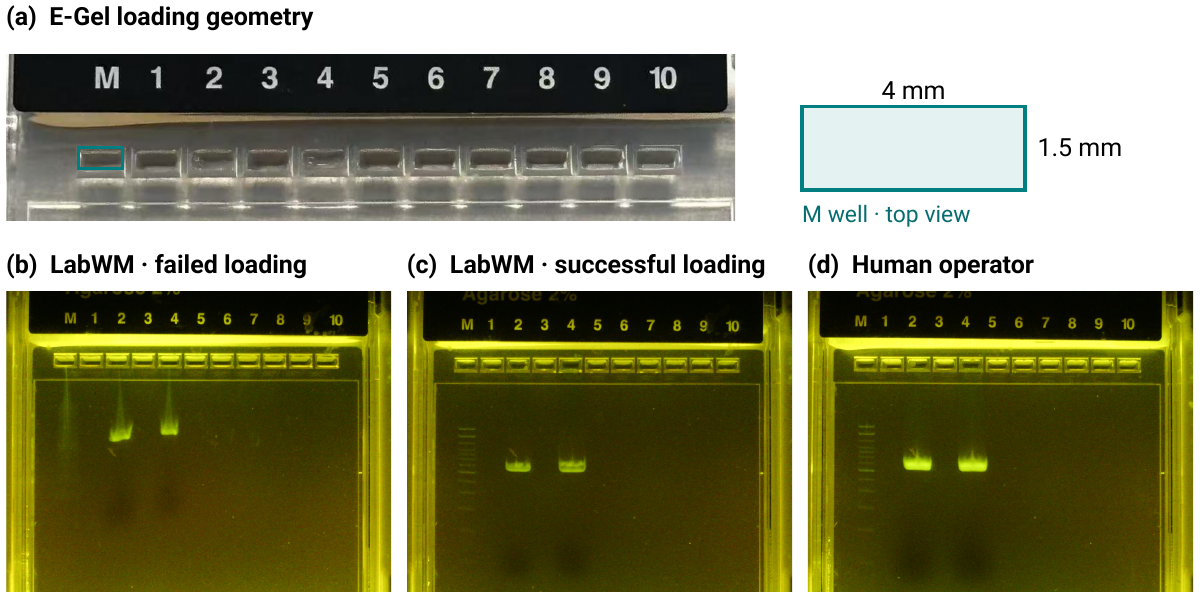}
\caption{\textbf{Gel-loading precision and end-to-end PCR readouts.}
\textbf{(a)} Top view of the E-Gel wells. The outline marks the DNA ladder well (M). The diagram gives the dimensions of its opening.
\textbf{(b)} In the failed robotic run, the pipette tip entered M too deeply. Bands are visible in sample lanes 2 and 4, but the ladder is unresolved.
\textbf{(c)} In the successful robotic run, the bands in lanes 2 and 4 lie near the expected 700~bp position.
\textbf{(d)} The manual run shows sample bands at a similar position relative to the 100~bp DNA ladder in lane M.}
\label{fig:end-to-end-gels}
\end{figure}

We tested whether \ourmethod{} could execute the PCR workflow on laboratory hardware, starting with prepared reaction tubes (Appendix~\ref{app:pcr-preparation}). Completion required successful tube loading, PCR programming and amplification, tube removal, gel loading and electrophoresis. The final E-Gel image also had to show a resolved DNA ladder in lane M and visible bands in the two designated sample lanes (2 and 4). Gel loading imposes a physical constraint: each well has a \(4\,\mathrm{mm} \times 1.5\,\mathrm{mm}\) opening. The robot must align the pipette tip with this opening and control its insertion depth. In one run, the tip entered the marker well (M) too deeply during DNA ladder loading. Sample bands were visible in lanes 2 and 4, but the marker lane lacked a resolved ladder (Fig.~\ref{fig:end-to-end-gels}b). In the successful robotic run, both sample bands migrated close to the seventh ladder band, consistent with the expected product size of approximately 700~bp. The manual run showed bands at a similar position relative to its ladder (Fig.~\ref{fig:end-to-end-gels}c,d).

Together, the narrow well opening and the gel readout show that the robot achieved the positioning precision required to complete this workflow. Table~\ref{tab:full-pipeline-manual} reports elapsed and hands-on time for the complete workflow.

\begin{table}[!t]
\centering
\caption{\textbf{End-to-end PCR workflow on laboratory hardware.} Time and cost are averaged over all attempted runs, including failures. A checkmark indicates that all workflow steps were completed and the final E-Gel image met the readout criteria.}
\label{tab:full-pipeline-manual}
\begingroup
\small
\setlength{\tabcolsep}{3pt}
\renewcommand{\arraystretch}{1.03}
\begin{tabular*}{\linewidth}{@{\extracolsep{\fill}}lcccc@{}}
\toprule
\benchmarkbold{Method} & \benchmarkbold{Total time} & \benchmarkbold{Hands-on time} & \benchmarkbold{Workflow} & \benchmarkbold{Operating cost} \\
 & (min/run) & (person-min/run) & \benchmarkbold{completed} & (USD/run) \\
\midrule
\ourmethod{} (full pipeline) & 89 & 0 & $\checkmark$ & --- \\
Traditional lab (manual) & 49 & 49 & $\checkmark$ & 0 \\
\bottomrule
\end{tabular*}
\endgroup
\end{table}

%% file: sections/conclusion.tex
\section{Conclusion}
\label{sec:conclusion}

Experimental expertise includes knowing when to proceed, when to repeat a measurement and when to adapt a procedure.
The observations that inform these decisions often go unrecorded, making this expertise difficult to share across laboratories.
We introduced a Physical AI platform that connects laboratory perception to experimental execution through a dynamic 4D laboratory world model (\ourmethod{}).

The world modeling layer combines multimodal recordings, instrument telemetry and standard operating procedures to reconstruct how an experiment unfolded.
The \ontology{} links each protocol step to its preconditions, expected effects and corresponding instrument events.
\ourmethod{} aligns these events with the motion of hands and objects in the reconstructed scene.
Researchers can then trace a measurement back to the sample and the sequence of operations that produced it.

In the physical execution layer, \ourmethod{} serves as the lab brain, helping AI agents decide what to do next and verify the outcome of each action.
The instrument CUA module of \physicalide{} operates instrument software and checks the resulting settings against the protocol.
Its sim-to-real robotic manipulation module develops and transfers robotic skills from simulation to laboratory hardware.
Feedback from supervised robot trials can refine both the simulation and the skills used in subsequent experiments.
As laboratory world models accumulate evidence from successive experiments, laboratories could evolve from environments that execute scientific procedures into systems that retain and build upon experimental experience.

%% file: sections/authors.tex
\section*{Author List}
\label{sec:labos-authors}

\subsection*{Core contributors}
Kaize~Wu, Binxu~Li, Kelsey~Fu, Runchuan~``Ricky''~Feng

\subsection*{Contributors}
Di~Yin, Junze~Zhang, Brian~Chang, Peiqi~Liu, Yu~Long, Ming~Yin

\subsection*{Advisors}
Shilong~Liu, Xu~Kuang, Le~Cong, Mengdi~Wang

%% file: sections/appendix.tex
\setcounter{figure}{0}
\renewcommand{\thefigure}{S\arabic{figure}}
\renewcommand{\theHfigure}{supp.\arabic{figure}}

\begin{center}
    {\Large\bfseries Appendix}
\end{center}

\section*{Overview}
\begin{figure}[!ht]
    \centering
    \includegraphics[width=\linewidth]{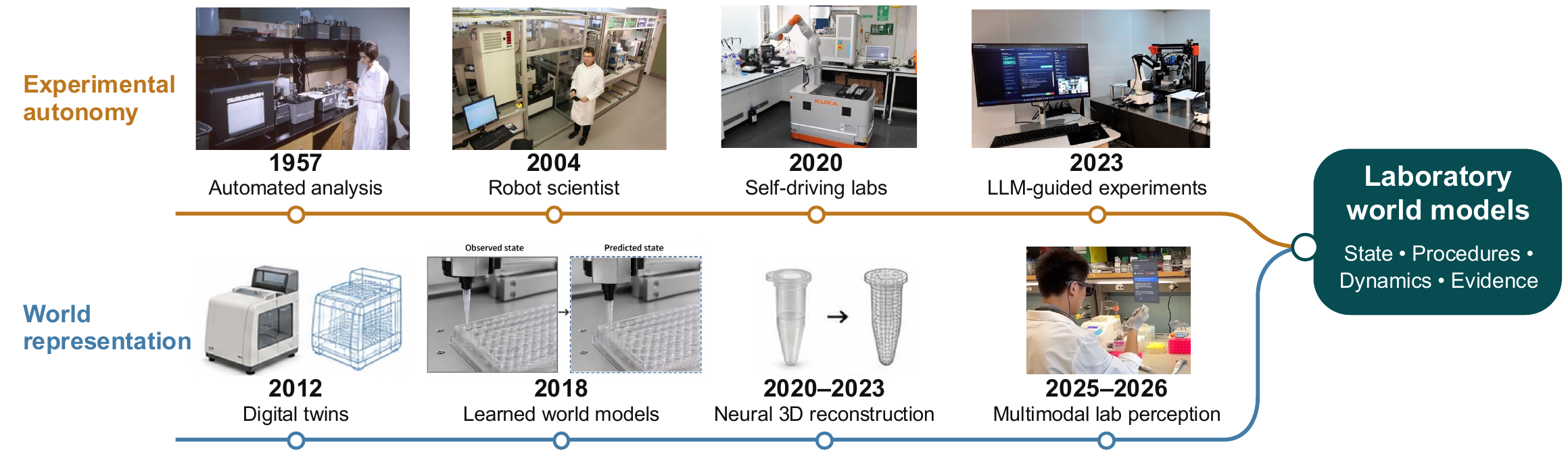}
    \caption{\textbf{Converging foundations of laboratory world models.}
    Advances in experimental autonomy expanded the range of tasks machines could perform, while advances in world representation made it possible to model physical environments and their dynamics.
    Laboratory world models bring these capabilities together by linking physical states and changes to experimental procedures and supporting evidence.
    Dates mark research milestones and may differ from the dates of the photographs.
    \textbf{Image credits.} AutoAnalyzer (CDC/Cecile Duncan, 1966)~\cite{cdc_autoanalyzer1966}, Robot Scientist Adam (Aberystwyth University)~\cite{adam_photo2009}, mobile robotic chemist (University of Liverpool)~\cite{burger2020mobile,nolan2021robots}, Qumus (2026)~\cite{shi2026qumus} illustrating LLM-guided experimentation~\cite{boiko2023autonomous}, and LabOS~\cite{cong2025labos}.}
    \label{fig:labwm-foundations}
\end{figure}

Supplementary Fig.~\ref{fig:labwm-foundations} traces the development of experimental autonomy and world representation.
\begin{itemize}
    \item \S\ref{app:4d-reconstruction} presents the full HARMONY300 and ARCTIC benchmark results alongside views of the reconstructed wet laboratory (\S\ref{app:4d-reconstruction-evaluation}), followed by the interactive viewer built from that scene (\S\ref{app:interactive-world-model}).
    \item \S\ref{app:labwm-ide} lists the instruments and task counts for the Scientific CUA Bench (\S\ref{app:cua}) and describes robotic skill development, trial selection and hardware verification (\S\ref{app:sim-to-real}).
    \item \S\ref{app:pcr-preparation} gives the reaction composition, primer sequences and cycling conditions for the end-to-end PCR workflow.
\end{itemize}

\FloatBarrier

\section{4D Reconstruction}
\label{app:4d-reconstruction}

\subsection{Reconstruction Results}
\label{app:4d-reconstruction-evaluation}
Sections~\ref{sec:scene-reconstruction} and~\ref{sec:motion-reconstruction} describe the reconstruction methods. Here we report the full benchmark results and show how the scene reconstruction represents a working laboratory.

\subsubsection{Scene geometry and appearance on HARMONY300}
\begin{table}[!htbp]
\centering
\caption{\textbf{Single-view scene reconstruction on HARMONY300.} We score furniture geometry on the 100 easy rooms and appearance on all 300 rooms. $^*$SAM3D uses HARMONY masks. GPT-6.3 Astra is the zero-shot baseline. Bold values mark the best mean for each metric. Dashes indicate unreported values.}
\label{tab:scene-harmony300}
\begingroup
\small
\setlength{\tabcolsep}{4pt}
\resizebox{\linewidth}{!}{%
\begin{tabular}{@{}lccccccc@{}}
\toprule
 & \multicolumn{4}{c}{\benchmarkbold{Geometry, 100 easy rooms}} & \multicolumn{3}{c}{\benchmarkbold{Appearance, 300 rooms}} \\
\cmidrule(lr){2-5}\cmidrule(l){6-8}
\benchmarkbold{Method} & Chamfer\,$\downarrow$ & F@0.1\,$\uparrow$ & F@0.01\,$\uparrow$ & F@0.001\,$\uparrow$ & N-CLIP\,$\downarrow$ & PL\,$\downarrow$ & LPIPS\,$\downarrow$ \\
\midrule
SAM3D$^*$~\cite{sr_chen2025sam3d} & 0.056 & 81.79 & 14.44 & 0.089 & -- & -- & -- \\
VIGA~\cite{sr_yin2026viga} & 0.055 & 83.90 & 12.67 & 0.074 & -- & -- & -- \\
CAST~\cite{sr_yao2025cast} & 0.052 & 85.70 & 14.39 & 0.093 & -- & -- & -- \\
HARMONY~\cite{sr_sun2026harmony} & 0.049 & 89.82 & 19.47 & 0.130 & 0.107 & 0.053 & 0.563 \\
AHa-3D~\cite{sr_xu2026aha3d} & 0.039 & 91.89 & -- & -- & 0.084 & 0.025 & 0.395 \\
GPT-6.3 Astra (max effort) & 0.037 & 92.37 & 21.06 & 0.141 & 0.062 & 0.025 & 0.320 \\
\midrule
\benchmarkbold{LabWM Scene Reconstruction} & \benchmarkbold{0.033} & \benchmarkbold{93.62} & \benchmarkbold{24.13} & \benchmarkbold{0.147} & \benchmarkbold{0.044} & \benchmarkbold{0.011} & \benchmarkbold{0.245} \\
\bottomrule
\end{tabular}%
}
\endgroup
\end{table}

\FloatBarrier

\subsubsection{Hand and object motion on ARCTIC}

\begin{table}[!htbp]
\centering
\caption{\textbf{Egocentric motion reconstruction on 34 ARCTIC validation sequences.} $^\dagger$The marked methods use HOPformer's hand crops based on projected reference joints. CDev and MDev measure contact and motion deviation. MRRPE measures left-hand (r/l) and object (r/o) position errors relative to the right hand. ACC measures hand (h) and object (o) acceleration error. MPJPE measures wrist-relative joint position error and AAE measures articulation angle error. Success is the percentage of object surface points whose position error does not exceed 5\% of the object diameter. Bold values mark the best mean.}
\label{tab:motion-arctic}
\begingroup
\small
\setlength{\tabcolsep}{4pt}
\resizebox{\linewidth}{!}{%
\begin{tabular}{@{}lccccccccc@{}}
\toprule
\benchmarkbold{Method} & CDev & MRRPE$_{\mathrm{r/l}}$ & MRRPE$_{\mathrm{r/o}}$ & MDev & ACC$_{\mathrm{h}}$ & ACC$_{\mathrm{o}}$ & MPJPE & AAE & Success \\
 & mm\,$\downarrow$ & mm\,$\downarrow$ & mm\,$\downarrow$ & mm\,$\downarrow$ & m/s$^2$\,$\downarrow$ & m/s$^2$\,$\downarrow$ & mm\,$\downarrow$ & $^\circ$\,$\downarrow$ & \%\,$\uparrow$ \\
\midrule
ArcticNet-SF~\cite{mr_fan2023arctic} & 44.1 & 33.9 & 36.8 & 11.8 & 6.3 & 11.3 & 22.9 & 8.0 & 59.0 \\
ArcticNet-LSTM~\cite{mr_fan2023arctic} & 44.5 & 39.3 & 39.0 & 8.1 & 4.3 & 7.2 & 23.8 & 8.0 & 59.1 \\
Prakash \& Gupta~\cite{mr_fan2024benchmarks} & 42.1 & 32.5 & 34.0 & 11.9 & 5.6 & 10.2 & 20.5 & 7.4 & 65.7 \\
JointTransformer~\cite{mr_fan2024benchmarks} & 35.0 & 34.0 & 29.9 & 10.4 & 6.9 & 10.1 & 20.0 & 4.9 & 76.2 \\
HOPformer$^\dagger$~\cite{mr_bansal2026hopformer} & 31.9 & 31.1 & 29.4 & 7.3 & 4.8 & 6.2 & 16.1 & 5.0 & 82.4 \\
\midrule
\benchmarkbold{LabWM Motion Reconstruction}$^\dagger$ & \benchmarkbold{22.8} & \benchmarkbold{28.3} & \benchmarkbold{24.4} & \benchmarkbold{1.5} & \benchmarkbold{1.5} & \benchmarkbold{1.1} & \benchmarkbold{15.6} & \benchmarkbold{4.7} & \benchmarkbold{86.0} \\
\bottomrule
\end{tabular}%
}
\endgroup
\end{table}

\FloatBarrier

\input{sections/case_studies}
\input{sections/interactive_world_model}

\clearpage
\section{\physicalide{}}
\label{app:labwm-ide}

\subsection{Scientific CUA Bench: Instruments and Tasks}
\label{app:cua}

Table~\ref{tab:cua-instruments} lists all seven instrument groups in the evaluation. The 104 tasks span instrument configuration, data acquisition and analysis. Section~\ref{sec:bench-device-c} describes how we verify task outcomes.

\begin{table}[!htbp]
\centering
\caption{\textbf{Instruments and task counts for the Scientific CUA Bench.} Figure~\ref{fig:cua-benchmark} and Table~\ref{tab:benchmark-overview} summarize results across all tasks listed here. A dash indicates an unconfirmed manufacturer.}
\label{tab:cua-instruments}
\begingroup
\small
\setlength{\tabcolsep}{4pt}
\renewcommand{\arraystretch}{1.12}
\begin{tabular*}{\linewidth}{@{\extracolsep{\fill}}lllr@{}}
\toprule
\benchmarkbold{Device} & \benchmarkbold{Function} & \benchmarkbold{Manufacturer} & \benchmarkbold{\# Tasks} \\
\midrule
C1000 Touch thermal cycler & PCR thermal cycling & Bio-Rad & 12 \\
Multichannel pipette & Liquid transfer & INTEGRA Biosciences & 12 \\
PCR thermal cycler & PCR thermal cycling & Eppendorf & 12 \\
Microscope & Optical imaging & --- & 12 \\
Microplate reader & Plate-based measurements & Molecular Devices & 27 \\
UV--Vis spectrophotometer & Absorbance spectroscopy & Agilent & 17 \\
Particle size analyzer & Hydrodynamic sizing & Malvern Panalytical & 12 \\
\bottomrule
\end{tabular*}
\endgroup
\end{table}
\FloatBarrier
\input{sections/sim_to_real_details}

\section{PCR Sample Preparation and Thermal Cycling}
\label{app:pcr-preparation}

We manually assembled each \(100\,\mu\mathrm{l}\) reaction with \(50\,\mu\mathrm{l}\) of \(2\times\) Phanta Flash Master Mix (Vazyme, P510), 10~ng of template DNA and \(0.4\,\mu\mathrm{M}\) of each primer. The forward primer was \(5'\)\texttt{-TATCAGGCACCGGGCTTGC-}\(3'\) and the reverse primer was \(5'\)\texttt{-GGCAACAAACTTCTCTCTGCTG-}\(3'\). We added nuclease-free water to the final reaction volume and transferred the prepared tubes to the robot for downstream handling in the robotic run.

The cycling program began with denaturation at \(98\,^{\circ}\mathrm{C}\) for 1~min. Each of the 30 cycles comprised \(98\,^{\circ}\mathrm{C}\) for 10~s, \(63\,^{\circ}\mathrm{C}\) for 5~s and \(72\,^{\circ}\mathrm{C}\) for 10~s. A final extension at \(72\,^{\circ}\mathrm{C}\) lasted 1~min. The expected amplicon length was approximately 700~bp. A 100~bp DNA ladder (Thermo Fisher Scientific) provided the size reference in lane M.

%% file: sections/case_studies.tex
\clearpage
\subsubsection{Reconstruction of a working laboratory}
\label{app:case-studies}

\begin{figure}[!h]
  \centering
  \includegraphics[width=\linewidth]{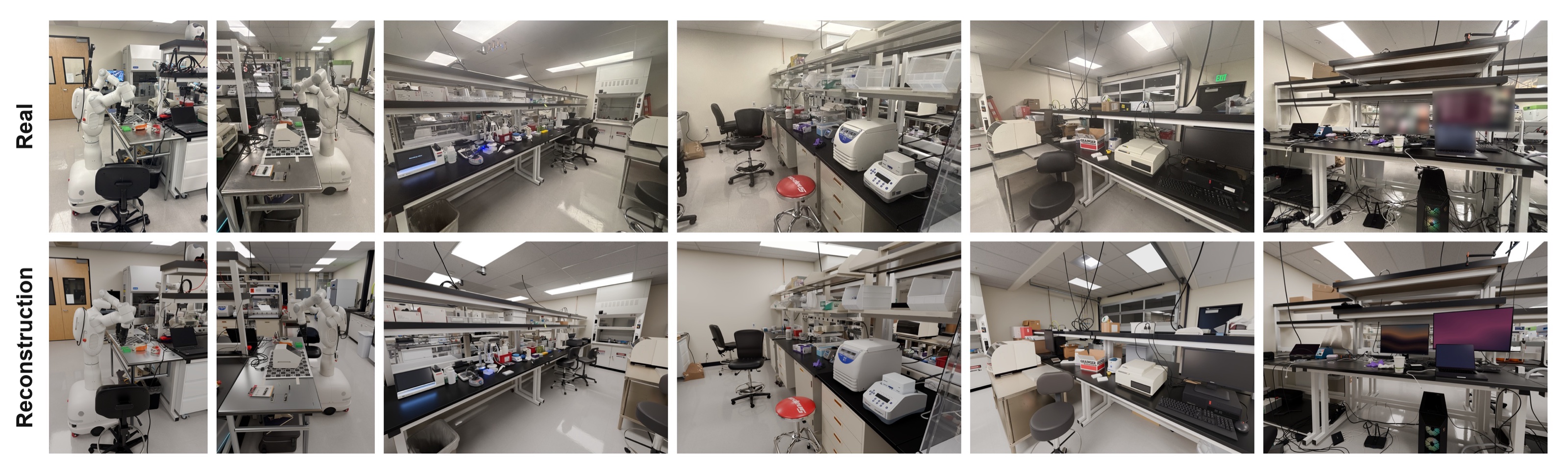}
  \caption{\textbf{Photographs and reconstruction of a wet laboratory.} Each column shows one viewpoint in the room. The top row shows the photograph and the bottom row shows the reconstruction rendered from a matching viewpoint.}
  \label{fig:case-real-reconstruction}
\end{figure}

\begin{figure}[!h]
  \centering
  \begin{subfigure}{0.495\linewidth}
    \centering
    \includegraphics[width=\linewidth]{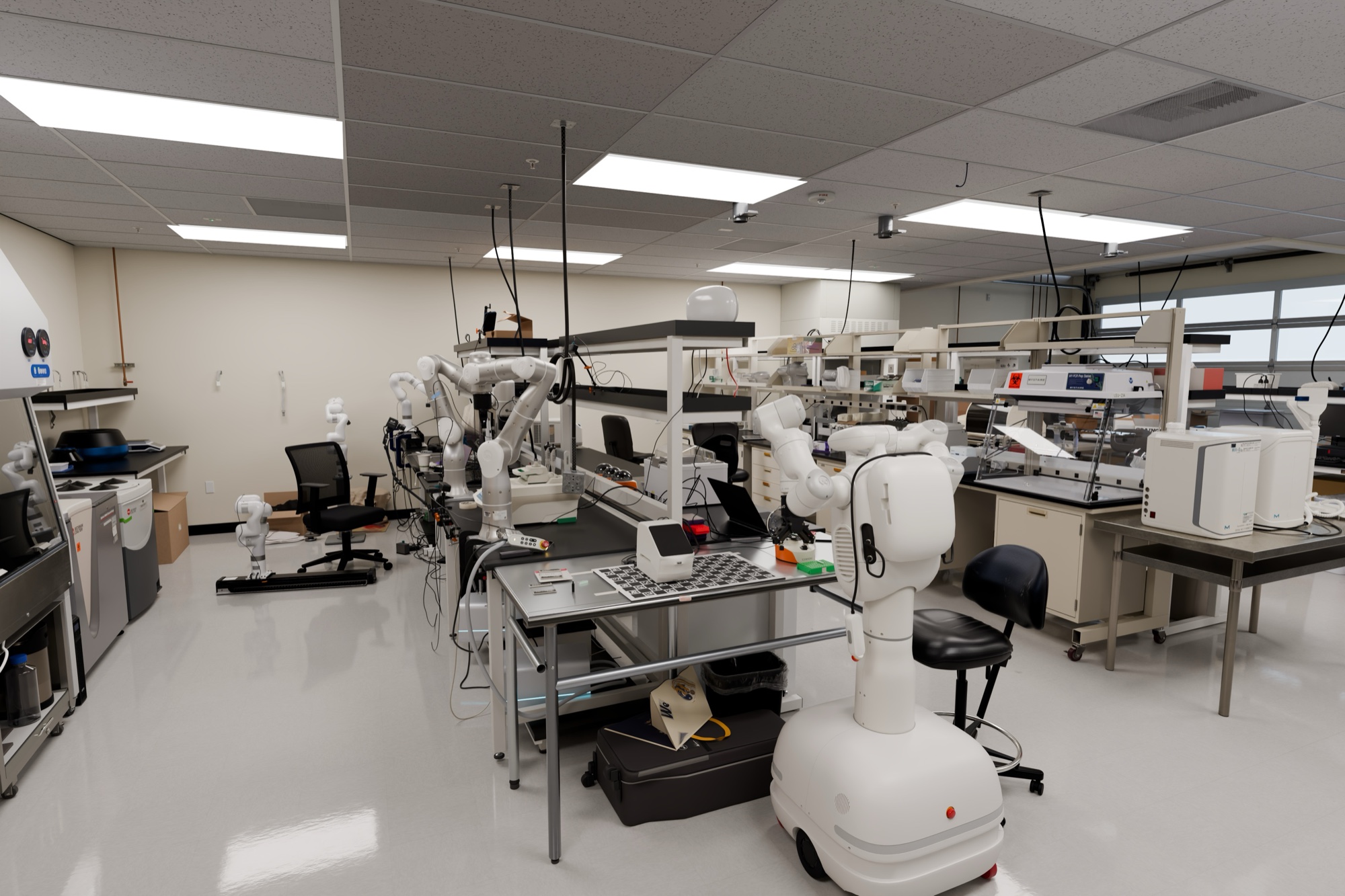}
    \caption{}
  \end{subfigure}\hfill
  \begin{subfigure}{0.495\linewidth}
    \centering
    \includegraphics[width=\linewidth]{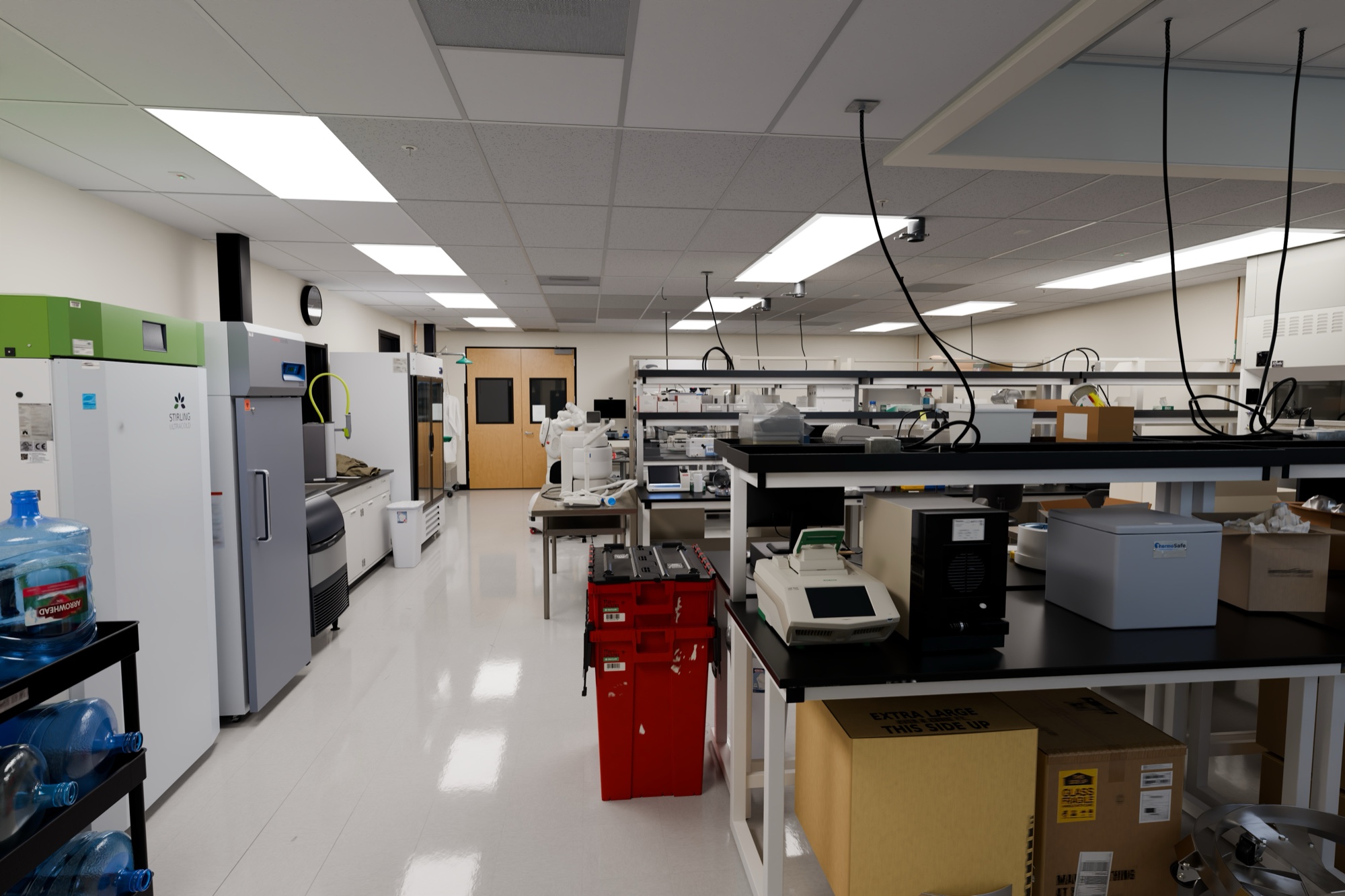}
    \caption{}
  \end{subfigure}
  \caption{\textbf{Interior views of the reconstructed laboratory.} Renders of the reconstruction from two viewpoints inside the room.}
  \label{fig:case-interior}
\end{figure}

\begin{figure}[!h]
  \centering
  \begin{subfigure}{\linewidth}
    \centering
    \includegraphics[width=\linewidth]{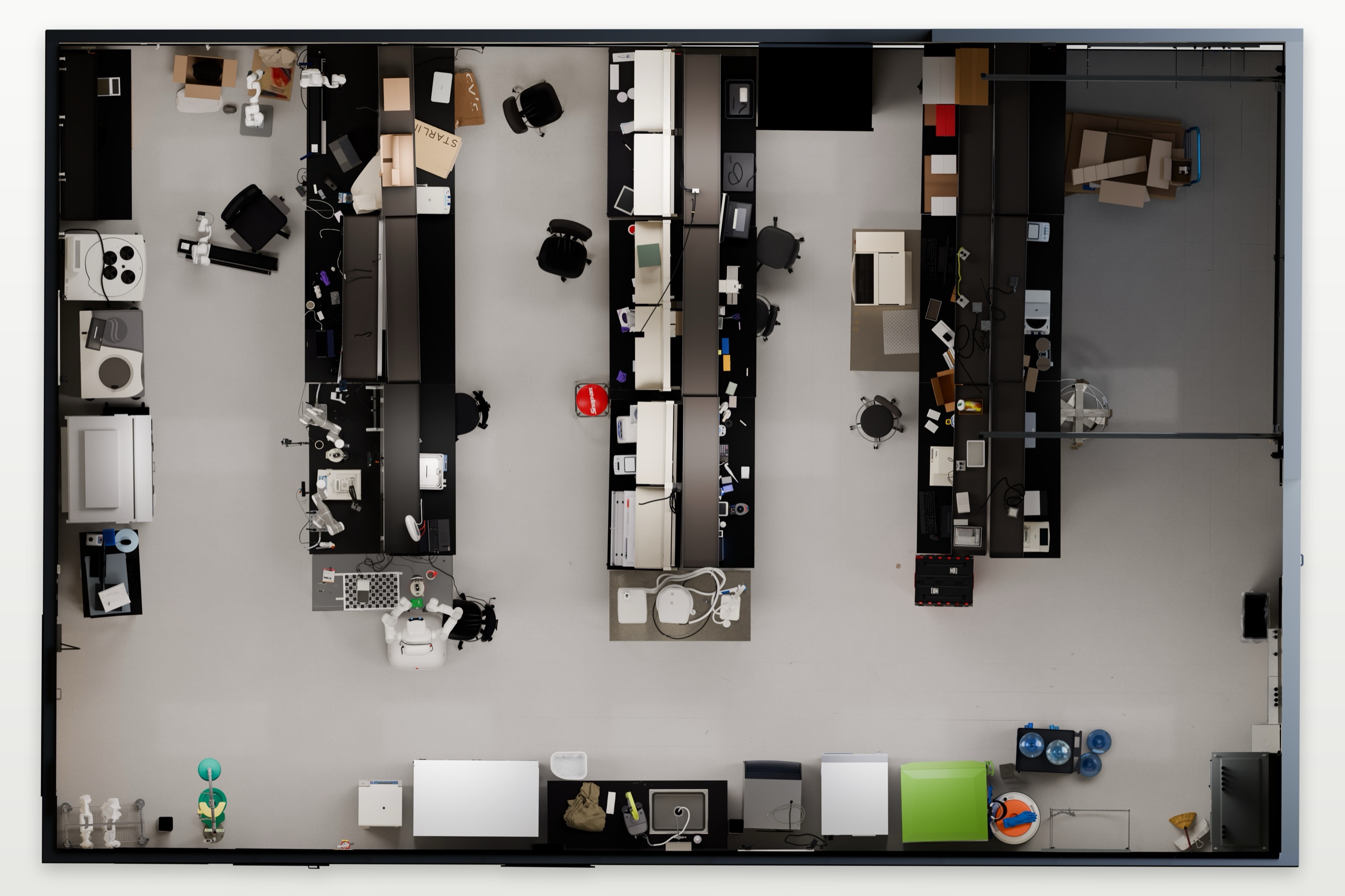}
    \caption{}
  \end{subfigure}

  \vspace{0.6em}
  \begin{subfigure}{0.495\linewidth}
    \centering
    \includegraphics[width=\linewidth]{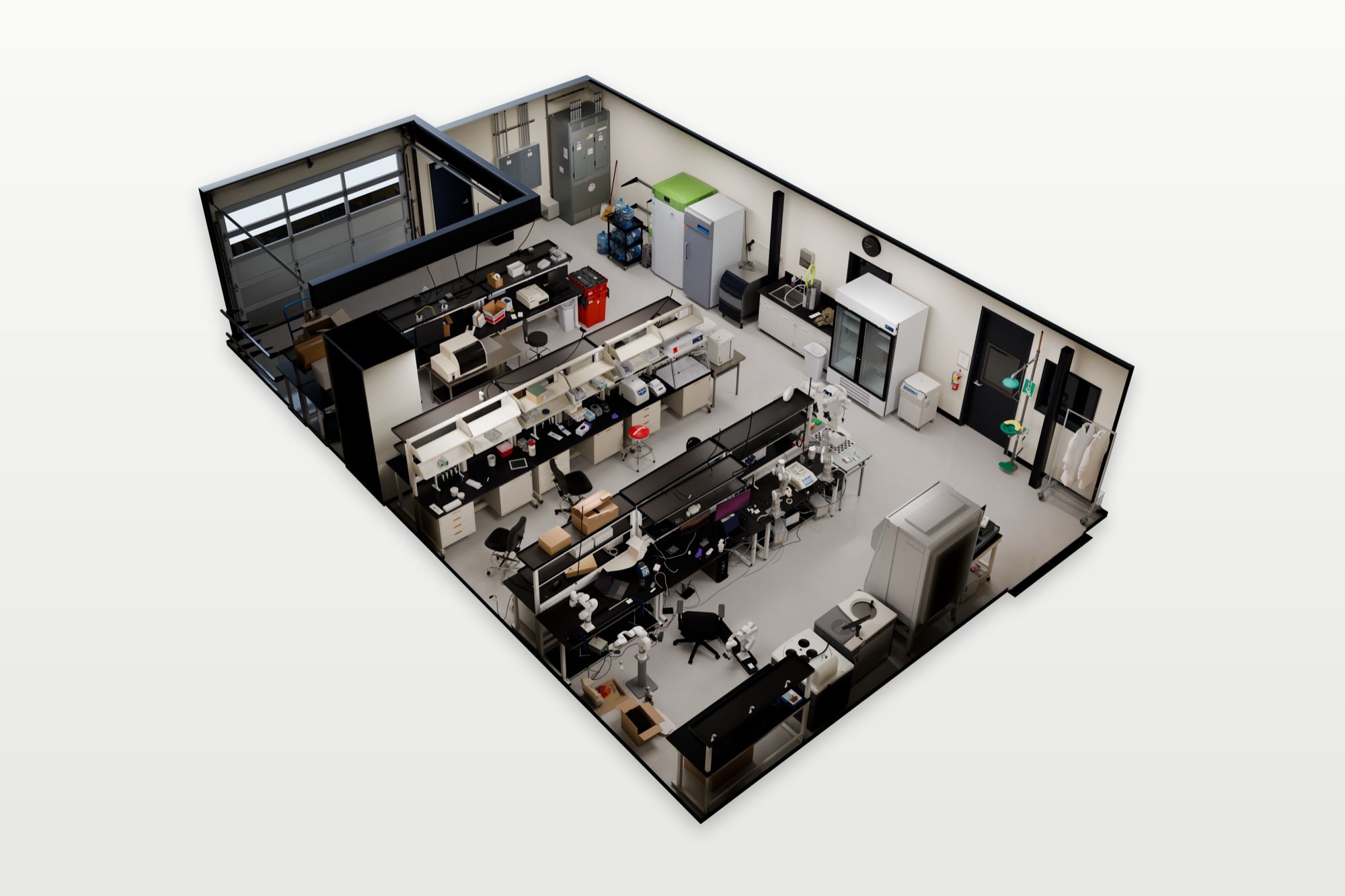}
    \caption{}
  \end{subfigure}\hfill
  \begin{subfigure}{0.495\linewidth}
    \centering
    \includegraphics[width=\linewidth]{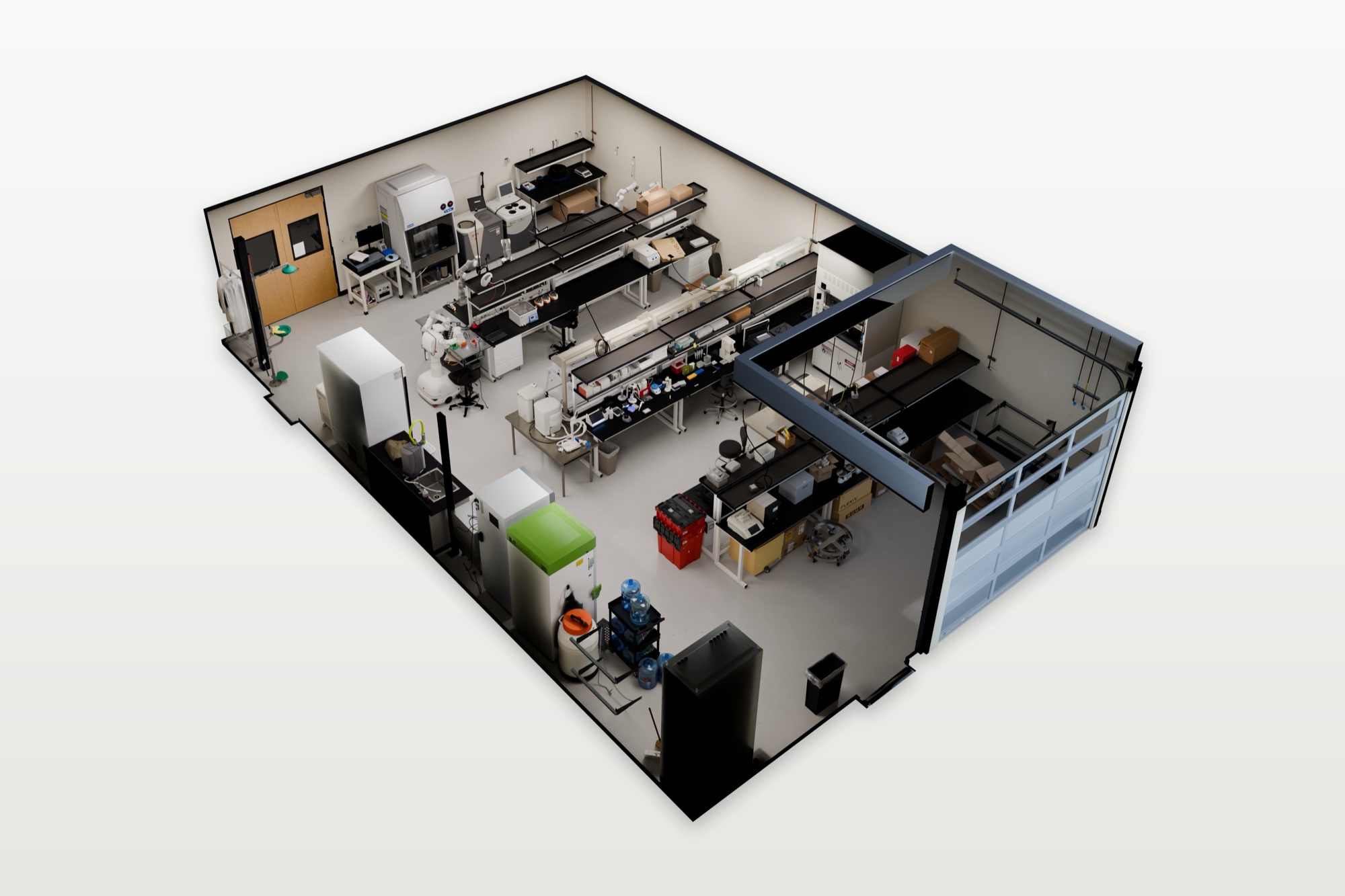}
    \caption{}
  \end{subfigure}
  \caption{\textbf{The reconstructed laboratory as a whole.} \textbf{(a)} Plan view. \textbf{(b, c)} Cutaway views from two opposite corners. The reconstruction covers the benches, instruments, storage and robots of the room.}
  \label{fig:case-room}
\end{figure}

We applied the scene reconstruction method described in Section~\ref{sec:scene-reconstruction} to a wet laboratory. The scene represents each bench, instrument and robot as a separate editable function. Figure~\ref{fig:case-real-reconstruction} compares photographs of the room with renders of the reconstruction, Fig.~\ref{fig:case-interior} shows the reconstruction from inside and Fig.~\ref{fig:case-room} shows the room as a whole.

\FloatBarrier

%% file: sections/interactive_world_model.tex
\clearpage
\subsection{Interactive Laboratory Viewer}
\label{app:interactive-world-model}

\begin{figure}[!h]
  \centering
  \includegraphics[width=\linewidth]{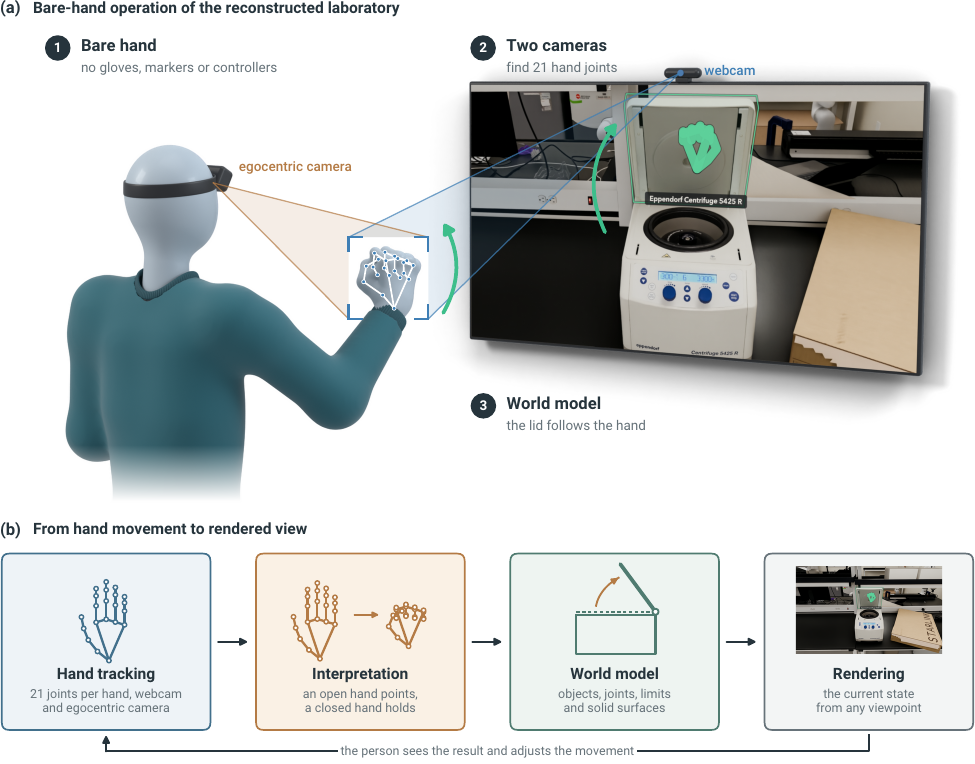}
  \caption{\textbf{Interactive laboratory world model.}
  \textbf{(a)} A person opens a centrifuge in the reconstructed laboratory by closing and raising one bare hand. A webcam (blue) and a head-mounted egocentric camera (orange) observe the hand. The person, screen and cameras are illustrated. The image on the screen is captured from the viewer, where the green hand shows the hand pose and the green outline marks the held lid.
  \textbf{(b)} Hand joints estimated from both camera views determine what the person points at or holds. The world model updates the state of the held object, and the viewer renders the result.}
  \label{fig:interactive-overview}
\end{figure}

We built an interactive viewer for the laboratory in Fig.~\ref{fig:case-room}.
A person moves through the room in a web browser and operates its instruments with bare hands (Fig.~\ref{fig:interactive-overview}).
The viewer needs no gloves, markers or handheld controllers, and it also works with the webcam alone.

\subsubsection{Scene interaction and rendering}
\paragraph{Operable scene.}
The scene contains 587 objects with 590 built-in joints, such as lids, doors, drawers, knobs and robot axes.
Each joint has an axis and limits, so a lid opens about its hinge and stops where the instrument stops.
Another 194 objects are free to be lifted or rolled.
A map of solid surfaces keeps the viewpoint and the robot arms from passing through walls and furniture.

\begin{figure}[!t]
  \centering
  \includegraphics[width=\linewidth]{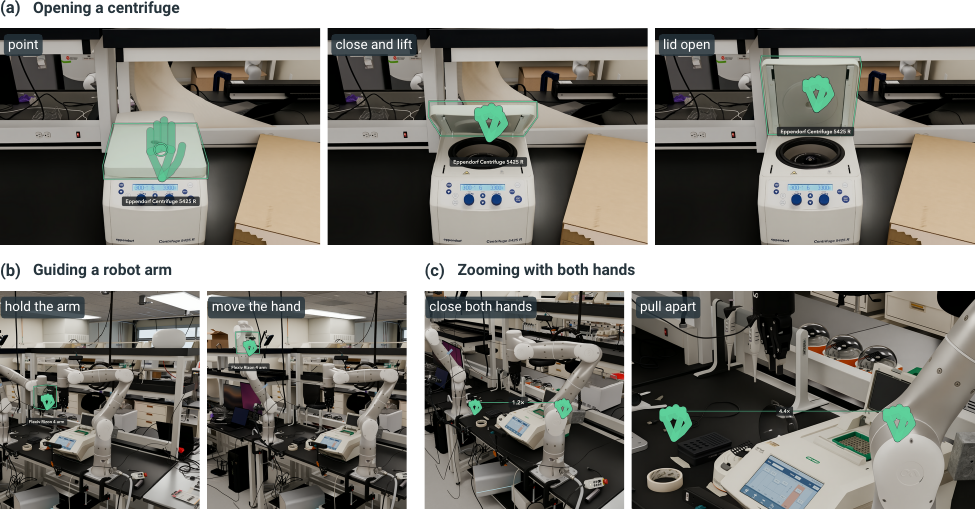}
  \caption{\textbf{Bare-hand operation of the reconstructed laboratory.}
  Green hands show the hand pose, and green outlines mark the selected part.
  \textbf{(a)} A closed hand lifts the lid of a centrifuge about its hinge.
  \textbf{(b)} A closed hand guides a robot arm, whose joints follow the movement.
  \textbf{(c)} Two closed hands moving apart enlarge the view.
  All images are captured from the viewer. Scripted hand poses replace the camera input so that the sequences can be repeated.}
  \label{fig:interactive-hands}
\end{figure}

\paragraph{Bare-hand control.}
A webcam faces the person, and a head-mounted egocentric camera sees the hands from above.
A hand tracker estimates 21 joints per hand in both views~\cite{zhang2020mediapipe}.
The webcam determines the position of the hand and whether it is closed.
The egocentric camera maintains the grasp when the webcam briefly loses the hand.
An open hand points at an object, and a fully closed hand holds it.
A relaxed or half-closed hand has no effect, which avoids unintended grasps.
While the hand is closed, the held part follows its movement within the limits of the joint.
The same rule opens a centrifuge lid, guides a robot arm (Fig.~\ref{fig:interactive-hands}) and lifts loose objects.
Closing both hands together and moving them apart enlarges the view.

\paragraph{Remote rendering.}
A single remote GPU renders the scene with physically based lighting and streams it as video, so the viewer runs on an ordinary laptop.
In our tests over a public network, the laptop received 58 to 60 frames per second.
The delay between a change of viewpoint and the corresponding frame was typically 117 to 150~ms.

\begin{figure}[!t]
  \centering
  \includegraphics[width=0.88\linewidth]{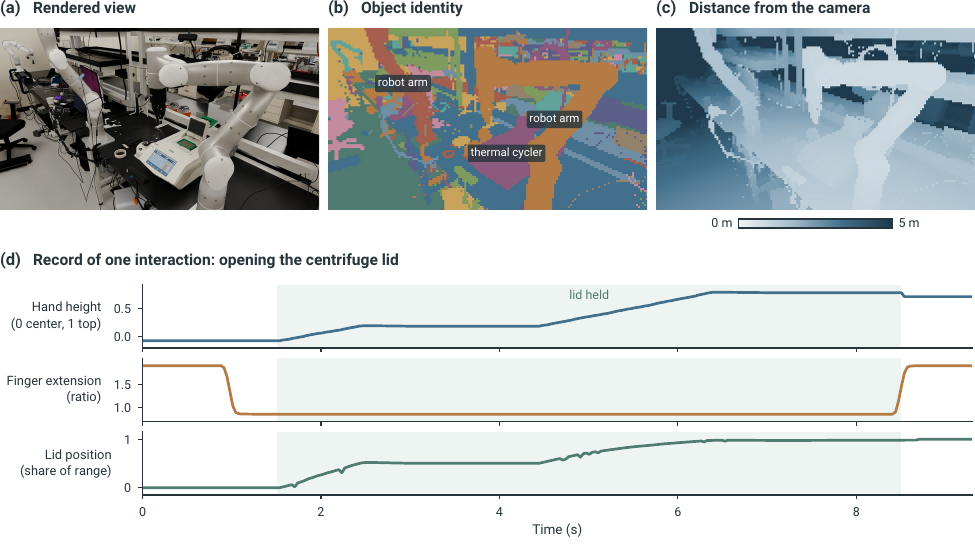}
  \caption{\textbf{Data available from the interactive world model.}
  \textbf{(a)} Rendered view of a robot workcell.
  \textbf{(b)} Object identity and \textbf{(c)} distance from the camera for the same view, queried from the scene on a grid of $160 \times 91$ points. Colors in (b) distinguish neighboring objects and can repeat.
  \textbf{(d)} Synchronized record of the interaction in Fig.~\ref{fig:interactive-hands}(a). Finger extension is the largest ratio, over the four fingers, of the distance from wrist to fingertip to the distance from wrist to knuckle. The hold (shaded) begins with the first movement after the hand closes, and the lid then follows the hand. The plateau near the middle is a scripted pause.}
  \label{fig:interactive-data}
\end{figure}

\paragraph{Recorded outputs.}
Every rendered view has exact labels because the state of the scene is known.
Figure~\ref{fig:interactive-data} shows the identity and distance of the surface at each sampled image point, and the movement of a hand together with the lid that it opens.

\FloatBarrier

\subsubsection{Potential uses and limitations}

\paragraph{Training of researchers.}
Simulated laboratories can improve learning outcomes and motivation, particularly in combination with conventional teaching~\cite{bonde2014gamified}.
A reconstruction could extend this approach from generic exercises to the instruments and layout of the trainee's own laboratory.
New members could rehearse a protocol before they use scarce instruments or hazardous materials.
Linked to the \ontology{} (Section~\ref{sec:ontology}), the viewer could check the preconditions of each step and point out a deviation as it occurs.

\paragraph{Training of agents and robots.}
The object labels and hand trajectories in Fig.~\ref{fig:interactive-data} could supervise perception models for transparent, reflective or rarely photographed equipment.
Demonstrations recorded in the viewer could also serve as the optional prior of a skill in \ourmethod{}-ACE (Appendix~\ref{app:sim-to-real}), as in vision-based teleoperation~\cite{qin2023anyteleop}.
Agents would then vary the layout and physical parameters in simulation before a hardware trial.

\paragraph{Visualization and planning.}
Researchers could test the placement of a new instrument, check whether a robot can reach it and compare layouts before moving equipment.
Combined with the 4D reconstruction, the viewer could replay an experiment from any viewpoint and show the instrument readings beside the action that produced them.
Remote collaborators could then inspect the same step and the evidence for it.

\paragraph{Supervision of robots.}
A supervisor could inspect a planned robot motion in the reconstructed laboratory before approving it on hardware.
Guiding the simulated arm by hand could provide a corrected motion when a skill fails.

\paragraph{Limitations.}
The viewer moves objects along their joints and does not simulate forces, liquids or the internal operation of instruments.
Hand tracking becomes less reliable in dim light and during fast movements.
We have not yet measured learning outcomes or trained models with data from the viewer, so the applications above remain to be evaluated.
\FloatBarrier

%% file: sections/sim_to_real_details.tex
\subsection{Sim-to-Real Robotic Manipulation}
\label{app:sim-to-real}

\subsubsection{Skill Specification and Controller Selection}

The \ontology{} (Section~\ref{sec:ontology}) specifies the instruments, materials, preconditions and expected effect of each workflow step.
Agents assign one or more skills to each step.
Each skill comprises an executable controller, its preconditions, its expected effect and a grader.
The grader evaluates the observed outcome against the expected effect.
The same specification applies to perception, manipulation, outcome verification and recovery.
Agents also develop the checks and recovery actions of the agent harness through this process.

The foundation model plans the sequence of actions and can generate control code during execution~\cite{s2r_liang2022code,s2r_firoozi2023foundation}.
The harness supplies context and tools and handles unexpected events.
Agents can implement a skill as a program~\cite{s2r_liang2022code} or a neural network such as a vision-language-action model~\cite{kim2024openvla}.
Both implementations undergo the same tests in simulation and on hardware.

Agents develop most skills directly in simulation.
\ourmethod{}-ACE also accepts an optional prior for a skill.
The prior can be a movement designed by the human supervisor or a trajectory recorded by teleoperation.
Agents use the prior as the seed of the skill and reproduce it in simulation.
They then vary the layout and the physical parameters across parallel environments and revise the skill until it passes the grader under these conditions~\cite{mimicgen2023}.
The prior sets the starting point of a skill, and practice in simulation establishes its robustness and its generalization to new layouts.
A skill that starts from a prior undergoes the same tests in simulation and on hardware as every other skill.

Controller selection depends on the required precision and the consequences of failure.
Formal verification of foundation models remains difficult~\cite{s2r_corsi2026verifiable}.
This limits their use in safety-critical decisions~\cite{s2r_rudin2019stop,s2r_robey2024jailbreaking}.
Tight tolerances also challenge learned controllers~\cite{s2r_yue2026prism,s2r_yu2025forcevla}, including those used in laboratory manipulation~\cite{s2r_lan2025autobio}.
For example, the E-Gel well in the PCR workflow has a \(4\,\mathrm{mm} \times 1.5\,\mathrm{mm}\) opening (Fig.~\ref{fig:end-to-end-gels}a).
Adjacent pipette tips in a 384-position rack are 4.5~mm apart.

We pair planning by a foundation model with a library of reusable skills~\cite{s2r_ahn2022saycan,s2r_fu2026capx,s2r_wang2023voyager}.
For steps that require precise, safety-critical or auditable execution, the \ontology{} specifies a deterministic program.
This allows reviewers to inspect the control logic and verify its checks~\cite{s2r_verma2018programmatically}.
The library accepts only deterministic programs for these steps.
Other steps can use learned controllers when the tolerances and risks permit.

\subsubsection{Parallel Simulation and Trial Selection}

The 4D world model supplies the reconstructed scene (Section~\ref{sec:scene-reconstruction}) and the physical parameters of the robot and labware.
Agents record whether each parameter was measured on hardware, derived from measurements or assumed.
These parameters include dimensions, mass, friction and compliance.
Agents vary the initial layout and perturb physical parameters across parallel environments using domain randomization~\cite{s2r_tobin2017domain}.
Available computing resources determine the number of parallel environments.
The fraction of trials that pass the grader estimates the success rate of each skill.

Robot time is limited and each trial requires supervision.
Agents therefore maintain a ranked queue of candidate trials.
A trial enters the queue after agents test the same executable files in simulation and record the predicted outcome.
Trials that constrain parameters shared by several skills have high information value.
A low simulated success rate indicates a high risk of failure.
Testing such skills early can reveal problems before agents develop dependent steps.
Skills that restore a known workspace state can reduce the need for manual resets.
One example is returning a tool to its holder.

Agents assign two scores from zero to three. One measures trial difficulty. The other measures the fraction of the workflow that depends on the trial.
For up to three assumed parameters per trial, they also score how many skills depend on each parameter using the same scale.
Higher scores increase priority.
Each prior success on a similar trial lowers the priority of another attempt.
If a trial depends on a prerequisite with lower priority, agents raise the priority of the prerequisite to match.
Agents select trials in descending order of priority.
The supervisor can move a trial to the front of the queue.

\subsubsection{Hardware Feedback and Verification}

\ourmethod{}-ACE builds on simulation calibration from robot observations~\cite{s2r_chebotar2018closing}, scene reconstruction for robotic transfer~\cite{s2r_li2026agenticrsr,s2r_gu2026real2worlds2real} and joint refinement of simulators and models~\cite{s2r_yin2026robocoliseum}.
In \ourmethod{}-ACE, the skills under development determine which hardware trials to prioritize.
Measurements from those trials then update the shared simulation in which agents test all skills under development.

The supervisor monitors robot operation and reports discrepancies.
For each trial, agents record commanded and measured trajectories, contact forces, camera images and the grader's verdict.
They use these records and the supervisor's observations to revise the skill between trials.
Each record also defines a test that the simulation must reproduce within a specified tolerance.
If the simulation fails a test, agents revise the relevant geometry or physical parameters.
They replace assumed values with measurements when available and add newly observed instrument states to the model.

After each update, agents repeat the affected simulations and revise the priorities of pending trials or withdraw them.
The grader determines whether the robot achieved the expected effect.
Agents add verified skills to the library and return unverified skills to simulation for further revision.
For the transfer evaluation in Section~\ref{sec:bench-sim-to-real}, we freeze the skill library and agent harness before testing.